\documentclass[conference]{IEEEtran}
\IEEEoverridecommandlockouts
\usepackage{cite}
\usepackage{amsmath,amssymb,amsfonts}
\usepackage{algorithmic}
\usepackage{graphicx}
\usepackage{textcomp}
\usepackage{xcolor}
\usepackage{xurl}
\usepackage{booktabs}
\usepackage[hidelinks]{hyperref}
\usepackage[capitalise]{cleveref}
\usepackage{array}
\usepackage{xcolor}
\usepackage{caption}
\renewcommand{\tablename}{Table}
\def\BibTeX{{\rm B\kern-.05em{\sc i\kern-.025em b}\kern-.08em
    T\kern-.1667em\lower.7ex\hbox{E}\kern-.125emX}}
\begin{document}

\title{Beyond Endpoint Error: Evaluating Event-Based Optical Flow by Driving Outcomes}

\author{\IEEEauthorblockN{Joseph~Mitchell}
\IEEEauthorblockA{\textit{University of Birmingham}\\
jlm228@student.bham.ac.uk}
\and
\IEEEauthorblockN{Marika~Taylor}
\IEEEauthorblockA{\textit{University College London}\\
marika.taylor@ucl.ac.uk}
\and
\IEEEauthorblockN{Luca~Arnaboldi}
\IEEEauthorblockA{\textit{University of Birmingham}\\
l.arnaboldi@bham.ac.uk}
}

\maketitle

\begin{abstract}
Optical flow networks are ranked by endpoint error (EPE), averaged over the predicted flow field. An autonomous vehicle, however, does not plan and act directly on flow itself but on the quantities derived from it. These depend on spatial derivatives of the flow field that an average error ignores. Existing event-based datasets for optical flow networks lack data from a wide, diverse range of safety-critical driving scenarios. We ask whether a lower EPE means safer driving and provide the means to answer it. First, through a synthetic CARLA dataset of 1,350 staged hazard encounters with event streams and dense ground truth flow. Second, an open-loop protocol is established in which a network's flow on the recorded events decides when and how a vehicle reacts to a hazard. Evaluating three event-based flow networks and degrading ground-truth flow in controlled ways, we find that EPE is a poor predictor of safety. Networks with near-identical EPE on the hazard collide at rates differing more than fourfold. When we damage ground-truth flow in controlled ways, damage of similar EPE causes collisions in anywhere from under 1\% to 46\% of encounters, depending on how it distorts the derived time-to-collision and lateral velocity. Where existing benchmarks stop at flow accuracy, our dataset and protocol evaluate optical flow networks by what they cause a simulated vehicle to do.
\end{abstract}


\section{Introduction}

\begin{figure*}[t]
  \centering
  \includegraphics[width=\textwidth]{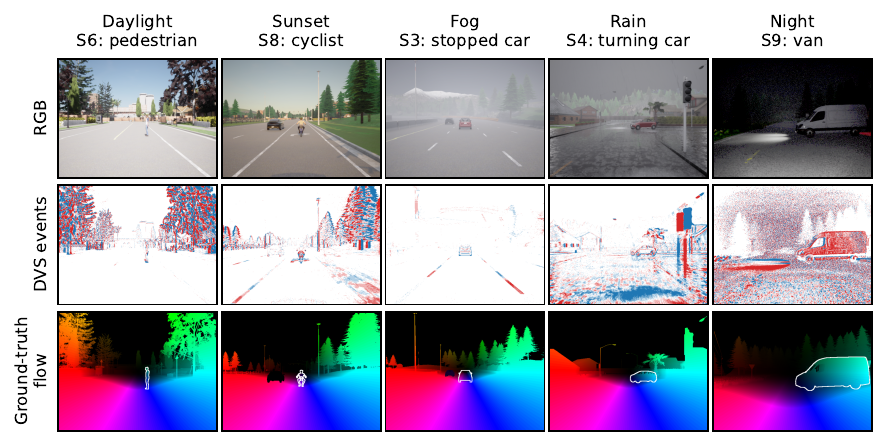}
  \caption{Hazard encounters with the hazard 12-20\,m from the camera in different illumination conditions: RGB image, DVS events, and ground-truth flow. Flow is scaled to each column's hazard, which is outlined in white. Case IDs from \cref{tab:hazard-encounters}.}
  \label{fig:illumination-grid}
\end{figure*}

Event cameras, or Dynamic Vision Sensors (DVSs), report per-pixel brightness changes as a stream of asynchronous events, giving the low latency and high dynamic range required by the many time-critical tasks involved in autonomous driving \cite{chen_event-based_2020, gallego_event-based_2022}. Optical flow estimated from these events supports tasks such as object tracking, trajectory prediction, and egomotion estimation \cite{chen_event-based_2020}. Approaches to optical flow estimation began with frame-based computation using convolutional neural networks (CNNs) \cite{fischer_flownet_2015, teed_raft_2020} and more recently, event-based approaches have emerged \cite{paredes-valles_taming_2023, liu_edcflow_2025, hamann_motion-prior_2025}. SNNs have also attracted particular interest as their sparse, event-driven computation suits the timing structure of event streams \cite{shariff_event_2024} and is expected to reduce energy consumption when deployed on neuromorphic hardware \cite{mohapatra_exploring_2019, steffen_neuromorphic_2019}. Whichever type of network is chosen, their performance is currently measured by accuracy on optical flow benchmarks, typically using endpoint error (EPE).

EPE is the Euclidean distance between predicted and true flow vectors, often averaged over all pixels in a frame \cite{baker_database_2011}. However, a vehicle that uses flow in avoiding a hazard, needs two things from it: how soon it will reach the hazard and how fast the hazard is moving across its path. The first is read from how quickly the hazard expands, that is, the divergence of the flow over it \cite{lee_theory_1976, cipolla_surface_1992, nunes_time--contact_2023, li_event-aided_2025}. The second is how quickly that image shifts sideways \cite{longuet-higgins_interpretation_1980}. Both depend on how the flow varies across the hazard, which EPE does not measure. Existing benchmarks average EPE over every pixel, most of which belong to the background, and even when restricted to the hazard, they measure the size of each pixel's error, not how errors vary across it. Whether a flow network is accurate and whether a vehicle using it avoids a collision are, therefore, different questions. For frame-based perception, component-level metrics are known to mispredict system-level outcomes \cite{wang_does_2023}, but for event-based flow the link between accuracy and driving outcomes remains untested. 

A major obstacle is the lack of event-based datasets that contain a large number of safety-critical scenarios, paired with protocols to test optical flow networks as part of an autonomous driving system. For this reason, we propose a new synthetic dataset which contains staged hazards across various scenarios (\cref{fig:illumination-grid}). Deployed vehicles combine several perception components such as object detection, segmentation, LiDAR and radar. In real-world driving, any of these could compensate for flow errors. So for evaluation, instead of proposing a driving stack, we also build a deliberately minimal, interpretable protocol where optical flow is the only perceived input. This is passed through a rule-based planning module built on Responsibility-Sensitive Safety (RSS) \cite{shalev-shwartz_formal_2018} and the kinematic bicycle model \cite{polack_kinematic_2017} for simulating the vehicle's trajectory as it performs the chosen manoeuvre. Evaluations are open-loop and networks only see events recorded along the vehicle's original path, so predicted flow decides when and how the vehicle acts. Together, these keep every network on identical inputs up to the moment of decision, so the only quantity that differs between runs is the flow, and any difference in driving outcomes is because of this.

Our contributions are summarised as:

\begin{itemize}
    \item A synthetic CARLA dataset of 1,350 scenarios across ten staged hazard encounters and five illumination conditions, with event-streams, RGB images, and dense ground-truth optical flow.
    \item An open-loop evaluation protocol which scores event-based flow networks by driving outcome. Its parameters, including response time, braking and lateral acceleration limits, are set in a configuration file so the protocol can be rerun with different settings.
    \item Evaluations of three event-based flow networks using the full dataset and protocol, with experiments which relate their errors to collisions, identify which derived quantities cause them, and test whether EPE predicts safety outcomes by damaging ground-truth flow in controlled ways.
\end{itemize}

\section{Dataset Generation}

\subsection{Hazard Encounters.}
\label{sec:scenario-description}

\begin{table}[h]
\centering
\caption{Hazard Encounter Cases. The 'ego' vehicle refers to the autonomous vehicle model (\cref{sec:open-loop-model}).}
\label{tab:hazard-encounters}
\footnotesize
\begin{tabular}{@{}ll@{}}
\toprule
Case ID & Scenario Description \\
\midrule
S1  & Parked car pulls out into ego's lane \\
S2  & Lead vehicle brakes hard \\
S3  & Lead vehicle changes lane, revealing a stopped car \\
S4  & Car at a signalised junction turns left across the ego lane \\
S5  & Oncoming vehicle pulls into the ego lane \\
S6  & Pedestrian steps into the ego lane \\
S7  & Cyclist swerves into the ego lane around a parked car \\
S8  & Lead vehicle changes lane, revealing a slower cyclist \\
S9  & Van crosses from a side road into the ego lane \\
S10 & Overtaking vehicle cuts in ahead and brakes \\
\bottomrule
\end{tabular}
\end{table}

The dataset was focused on 10 particular hazard encounters an autonomous vehicle could face on the road, summarised in \cref{tab:hazard-encounters}. Each scenario was designed to force the ego vehicle to perform a safe and legal manoeuvre based on the expected motion of the hazard, provided through the network's flow predictions.

The scenarios in \cref{tab:hazard-encounters} are varied along four axes. The first is the surroundings, where each scenario is placed on three different CARLA maps, chosen from urban, suburban, rural, and highway layouts at sites with suitable road geometry. The second axis is the ego speed which, for the highest value, is set at the speed limit of the road the ego vehicle starts driving on for each site. There are two more speed variations, which are 10 or 20\,km\,h$^{-1}$ below this limit. The third axis is the motion of the hazard, which depends on the scenario case from \cref{tab:hazard-encounters}. This controls how intensely the hazard performs its manoeuvre. Specifically, this is either:
\begin{itemize}
    \item the hazard's speed (S1, S4, S6, S7, S8, S9)
    \item the hazard's deceleration (S2)
    \item how quickly the hazard is revealed (S3)
    \item the hazard's speed relative to the ego (S5, S10)
\end{itemize}
The fourth and final axis is the illumination conditions. There are five of these, namely: daylight, sunset, fog, rain, and night. Ultimately, this gives 3 x 3 x 3 x 5 = 135 scenarios per case and 1,350 scenarios in total. 

\subsection{DVS and Ground-Truth Data Generation.}
\label{sec:DVS-GT-Data-Gen}

The dataset was generated using CARLA 0.9.13 running in synchronous mode. As the networks in the evaluations were trained using the DSEC dataset \cite{gehrig_dsec_2021}, the DVS in CARLA was configured to replicate the camera used in its original creation. In particular, the DVS had a resolution of $640{\times}480$, a field of view of 58.6°, and events were captured from a monocular DVS rather than stereo. Optical flow networks trained using DSEC typically use only the data provided from the left camera so a monocular DVS was used \cite{cuadrado_optical_2023,tian_sdformerflow_2024, tian_sdformerflow_2024-1}. DSEC provides event data at a rate of 10\,Hz and this is what networks are trained for. Therefore, the simulations in CARLA were run at a fixed time step of 5\,ms (200\,Hz) to generate 20 frames worth of event data per 100\,ms inference window, giving a tick rate fine enough to capture events. In the open-loop simulation model, 20\,ms sliding windows ($T_s$) were used to address the frequency limitation, so downstream plan-and-act decisions were not limited to being made at 100\,ms intervals. Ground truth was generated from CARLA's depth and instance segmentation cameras, rendered every 20\,ms to match the sliding-window step, together with logged poses of the ego vehicle and the hazard. CARLA's optical flow camera was not used as it records each pixel's instantaneous speed \cite{carla_docs_sensors} and stores coarsely rounded (10-bit) backward flow \cite{wan_emotive_2025}, whereas the networks predict how far each pixel moves forward over a 100\,ms window. Details on how ground-truth data is computed can be found in Supplementary \cref{sp:ground-truth-data}. 

\subsection{Selecting Sites and Spawning Actors}
Each case is planned on three CARLA maps \cite{dosovitskiy_carla_2017} spanning urban (Town10HD), suburban (Town02), and rural (Town07) roads, with Town01, Town03, Town04, Town05, or Town06 as backups where no suitable site exists or post-capture tests fail. Straight-road scenarios need a straight stretch with a constant speed limit, no junctions, and the appropriate lane layout dependent on the scenario (e.g. two same-direction lanes for S3) while scenarios such as S4 and S9 with hazards appearing from side roads required a junction. Pedestrian and cyclist scenarios are generated only on roads with speed limits of up to 60\,km\,h$^{-1}$. Candidate sites are ranked by best fit, for example, the lowest road curvature for straight road scenarios and intersections closest to right angles for junction scenarios. The hazard's manoeuvre is triggered, if not stationary, when the ego comes within the distance $d(T)$ it would close in $T=t_{confirm} + \sqrt{(2L/a_{lat})} + 0.5\,\mathrm{s}$. Here, $t_{confirm}$ is the time that the planning module needs to confirm the hazard, $L$ is the sideways distance needed to clear it, and $a_{lat}$ is the acceleration limit of the planning module, so that a perfect perceiver has enough time to confirm the hazard and take the appropriate action, with 0.5\,s to spare. The hazard and any lead vehicles then perform their scripted manoeuvres (e.g. pulling out, braking, changing lane). Recording starts after a short settling period with the ego at its desired speed and ends at the collision. There are checks post-recording which ensure each scenario is kept only if driving without intervening actions collides and the oracle avoids the hazard successfully with the default planning module settings, otherwise the process restarts.
\section{Open-loop Model}
\label{sec:open-loop-model}

The autonomous vehicle model is built around the Sense-Plan-Act paradigm. The optical flow network is the only component that is not fixed, enabling networks to be swapped and evaluated within the same model. Each network predicts a dense flow field constrained within the hazard vehicle mask. The CARLA instance segmentation sensor provides the mask geometry. The hazard's velocity is split into its component across the ego's path, $v_2$, estimated from the flow, and its component across the ego's heading, $v_f$, which a single camera cannot separate from the ego's own motion. Since expansion gives only the closing speed $v - v_f$, $v_f$ is taken from the simulator's recorded actor state. Fitting the flow within the hazard mask with an affine function of pixel position gives its divergence $\operatorname{div}$ over the window $T_w$ gives the time-to-collision (TTC) $\tau$, the distance to the hazard $z$, and the hazard's lateral velocity:
\begin{equation}
    \tau = \frac{2T_w}{\operatorname{div}}, 
    \label{eq:TTC}
\end{equation}
\begin{equation}
    \qquad z = (v - v_f)\,\tau,
    \label{eq:hazard-dist}
\end{equation}
\begin{equation}
    v_2 = \dot\beta_{\mathrm{self}}\, z,
    \label{eq:hazard-lat-velocity}
\end{equation}
where $v$ is the ego speed, and $\dot\beta_{\mathrm{self}}$ the hazard's own bearing rate from the flow's translation (Supplementary Section \ref{sp:av-model-sense}). TTC therefore depends on the spatial gradient of the flow over the hazard rather than on its magnitude.

The planning module applies Responsibility Sensitive Safety (RSS) \cite{shalev-shwartz_formal_2018},  a formal model of safe driving that defines safe distances when a situation becomes dangerous and the proper response to it. This gives the safe longitudinal distance as a function of $v$ and response time $\rho$. Assuming the ego accelerates up to $a_{\max,\mathrm{accel}}$ during the response time, reaching speed $v_\rho = v + \rho\, a_{\max,\mathrm{accel}}$, and then brakes at $a_{\min,\mathrm{brake}}$, while the hazard brakes at up to $a_{\max,\mathrm{brake}}$, the minimum longitudinal clearance distance is given by:
\begin{equation}
\begin{aligned}
    d_{\min,\mathrm{lon}} = \Big[\,&\frac{v + v_\rho}{2}\,\rho + \frac{v_\rho^{2}}{2a_{\min,\mathrm{brake}}} - \frac{v_f^{2}}{2a_{\max,\mathrm{brake}}}\Big]_+,\\
\end{aligned}
\label{eq:rss-lon}
\end{equation}
where $[x]_+=\max(0,x)$. Once a hazard has been confirmed over two consecutive windows, the planning module acts as soon as the hazard overlaps the ego's path, has stopped moving sideways (below a low-speed threshold of $|v_2| < 0.5$\,m\,s$^{-1}$, treated as negligible lateral motion), and is stationary or braking hard, or when the gap closes to RSS's safe distance if that comes first, swerving if a legal swerve exists and braking in a straight line otherwise.  The legal manoeuvres are evaluated using CARLA's lane and kerb geometry and the current positions of any other road users. The manoeuvre which requires the least amount of braking and then the least amount of lateral acceleration is selected. As the planner is deterministic, decisions can be traced back to the perceived state of the hazard. The selected manoeuvre is then executed using the kinematic bicycle model \cite{polack_kinematic_2017}. The resulting trajectory is checked for any collisions with the hazard, other road users, and the kerbs. A comprehensive description of the model is given in Supplementary \cref{sp:av-model}.

\section{Experiments}
\label{sec:experiments}

\subsection{Networks Evaluated.} The protocol tests whether the ranking of networks by EPE predicts the ranking of them by driving outcome. That question needs networks that span the designs used for event-based flow rather than networks matched to one another, so they are chosen based on three criteria. The first is that they are published networks trained on DSEC with publicly available checkpoints or code. Each reproduces its published DSEC accuracy, and together they cover spiking and non-spiking neurons as well as convolutional and transformer encoders. Two SNNs were selected, OF\_EV\_SNN (OF) \cite{cuadrado_optical_2023} and SDformerFlow (SD) \cite{tian_sdformerflow_2024, tian_sdformerflow_2024-1}, and STTFlowNet-en4 (ST), the non-spiking network against which SD was originally compared to \cite{tian_sdformerflow_2024, tian_sdformerflow_2024-1}.

OF is evaluated with its author's checkpoint, and SD and ST were retrained with their authors' code and configurations, reproducing the published DSEC accuracy (Supplementary \cref{sp:training}). Each keeps its input representation and time window. The networks differ in more than their neurons, even SD and ST, from the same paper and codebase, differ in attention mechanism, normalisation, and number of input windows. As EPE and driving outcome are compared for each network on the same encounters, any effect of these differences appears in both. Every 20\,ms, each network predicts the flow over the most recent 100\,ms window from that window's events (SD) or from those and the window starting 20\,ms earlier (OF and ST), so the two windows overlap rather than following back to back as in training (Supplementary \cref{sp:av-model-sense}). Differences in how and when the vehicle acts are therefore attributed to the flow predicted. Training details are provided in Supplementary \cref{sp:training}.

\subsection{Setup.} The networks were run on the DVS events of every scenario in the dataset, for every window in which the hazard is visible (windows where at least 400 pixels of the hazard are visible). The open-loop evaluations were then performed offline using the flow predictions from each model and the ground truth for the oracle. The results presented show each neural network and the oracle as 'drivers' of the ego vehicle, with planning module parameters frozen as described in Supplementary \cref{tab:plan-params}. We then ask whether collisions coincide with larger flow errors, which planning module input causes them, and whether EPE measures how dangerous a flow error is.

\begin{table}[b]
\centering
\caption{Collision rate (\%) with 95\% site-clustered bootstrap interval (CI) per case ID (\cref{tab:hazard-encounters}), 135 scenarios each. OF and SD are spiking networks and ST is a non-spiking one (\cref{sec:experiments}). A collision is contact with the hazard, another road user or the kerb. The CI resamples the 27 sites of each case (10{,}000 resamples), keeping each site's five illuminations together. All: all 1,350 scenarios.}
\label{tab:collision-by-scenario}
\footnotesize
\setlength{\tabcolsep}{2pt}
\renewcommand{\arraystretch}{1.08}
\begin{tabular}{@{}l@{\hspace{12pt}}r@{\hspace{6pt}}>{\scriptsize\color{black!60}}r@{\color{black!60}\scriptsize\,--\,}>{\scriptsize\color{black!60}}l@{\hspace{12pt}}r@{\hspace{6pt}}>{\scriptsize\color{black!60}}r@{\color{black!60}\scriptsize\,--\,}>{\scriptsize\color{black!60}}l@{\hspace{12pt}}r@{\hspace{6pt}}>{\scriptsize\color{black!60}}r@{\color{black!60}\scriptsize\,--\,}>{\scriptsize\color{black!60}}l@{}}
\toprule
& \multicolumn{3}{c}{OF} & \multicolumn{3}{c}{SD} & \multicolumn{3}{c}{ST} \\
\cmidrule(lr){2-4}\cmidrule(lr){5-7}\cmidrule(lr){8-10}
Case & \multicolumn{1}{c}{\%} & \multicolumn{2}{c}{95\% CI} & \multicolumn{1}{c}{\%} & \multicolumn{2}{c}{95\% CI} & \multicolumn{1}{c}{\%} & \multicolumn{2}{c}{95\% CI} \\
\midrule
S1  & 1.5 & 0.0 & 3.7 & 2.2 & 0.0 & 4.5 & 0.0 & 0.0 & 0.0 \\
S2  & 4.4 & 0.0 & 10.4 & 2.2 & 0.0 & 5.2 & 0.0 & 0.0 & 0.0 \\
S3  & 18.5 & 8.1 & 29.6 & 7.4 & 3.0 & 12.6 & 0.0 & 0.0 & 0.0 \\
S4  & 36.3 & 24.4 & 47.4 & 33.3 & 22.2 & 45.9 & 10.4 & 4.4 & 17.8 \\
S5  & 8.9 & 2.2 & 17.0 & 2.2 & 0.0 & 4.4 & 0.0 & 0.0 & 0.0 \\
S6  & 29.6 & 19.3 & 40.7 & 30.4 & 20.0 & 41.5 & 4.4 & 0.7 & 9.6 \\
S7  & 0.7 & 0.0 & 2.2 & 0.7 & 0.0 & 2.2 & 0.7 & 0.0 & 2.2 \\
S8  & 29.6 & 20.7 & 39.3 & 24.4 & 15.6 & 34.8 & 1.5 & 0.0 & 3.7 \\
S9  & 43.7 & 30.4 & 57.8 & 53.3 & 39.3 & 67.4 & 20.0 & 9.6 & 31.9 \\
S10 & 6.7 & 0.7 & 14.1 & 14.8 & 7.4 & 23.7 & 0.0 & 0.0 & 0.0 \\
\midrule
All & \textbf{18.0} & 14.7 & 21.4 & \textbf{17.1} & 14.0 & 20.4 & \textbf{3.7} & 2.2 & 5.4 \\
\bottomrule
\end{tabular}
\end{table}

\subsection{Performance Across Scenario Cases.}

ST has a lower or equal collision rate than both SNNs in every case (\cref{tab:collision-by-scenario}). Across the full dataset, it collides in 3.7\% of runs, about a fifth of the rate of either SNN (18.0\% for OF and 17.1\% for SD). Its collisions are concentrated in the two junction cases, S9 (20.0\%) and S4 (10.4\%), with fewer in S6 (4.4\%) and in five cases it does not collide at all. The hardest cases are shared by all three networks, in S9, where a van crosses the junction, and S4, where a vehicle turns across it. In both, the hazard moves across the ego's path, so avoiding it depends on judging where it is heading and when it will arrive. The easiest are S1, S2, and S7, where a parked car heads into ego's lane, the lead vehicle brakes, or a cyclist drifts in front of the ego, and collision rates are at most 4.4\%. The hazard in these scenarios barely moves sideways, so arrival time matters more than lateral velocity. Since the planning modules are shared but the networks differ in neuron model, architecture, input representation, and training, these rates are not a network comparison but a range of flow errors on the same encounters, which the rest of this section relates to the planning module's inputs.

\subsection{Flow Error Against Outcome.}

\begin{figure}[h]
  \centering
  \includegraphics[width=\columnwidth]{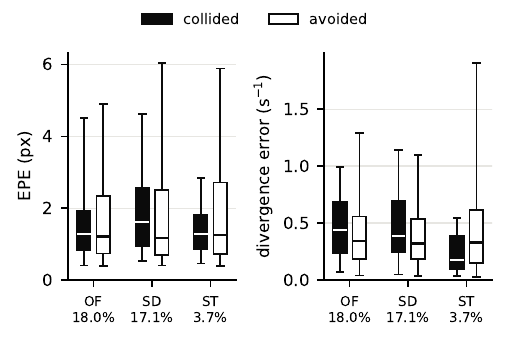}
  \caption{Flow errors on the hazard at the oracle's decision window, for collided and avoided scenarios: endpoint error (EPE, px) and divergence error $e_{\operatorname{div}}$ (s$^{-1}$, \cref{sp:av-model-sense}). Boxes show the median and quartiles, whiskers the 5th-95th percentiles. Networks as in \cref{tab:collision-by-scenario}, with collision rates below.}
  \label{fig:exp1-flow}
\end{figure}

EPE struggles to distinguish collided runs from avoided runs (\cref{fig:exp1-flow}). Compared within each case at the oracle's decision window, its AUROC is 0.38--0.46 for the three networks 
(Supplementary \cref{tab:auroc}). Nor do 1PE and 3PE, whose intervals all include or fall below 0.5, while AE separates only ST's outcomes (0.68), as its lateral velocity error does. The EPE medians differ by 5\% for OF (1.27 vs 1.21\,px) and are effectively equal for ST (1.28 vs 1.26\,px). SD's clear gap (1.62 vs 1.17\,px), reflects which cases it collides in, since within cases its EPE separates its outcomes no better than change (AUROC 0.46). Divergence error, which measures how wrongly the network sees the hazard expanding and from which TTC is derived, separates OF's and SD's outcomes better (medians 0.44 vs 0.34 and 0.39 vs 0.32\,s$^{-1}$; AUROC 0.57 and 0.58), but not ST's (0.17 vs 0.33\,s$^{-1}$; AUROC 0.46). Neither measure explains the gap between the networks. In their avoided runs, all three have similar median EPE (1.17--1.26px) and divergence error (0.32--0.34\,s$^{-1}$), yet ST collides in 3.7\% of scenarios against 17.1\% and 18.0\% for SD and OF respectively. Overall flow quality, measured by EPE, therefore does not predict these collisions, and the expansion alone, measured by divergence error, does so only for the SNNs (AUROC 0.57 and 0.58 compared to 0.46).

\begin{figure}[h]
  \centering
  \includegraphics[width=\columnwidth]{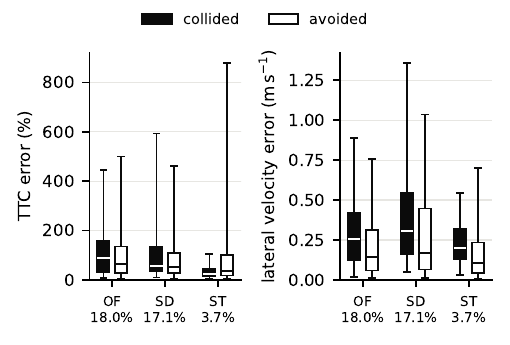}
  \caption{Errors in the planning module's inputs at the oracle's decision window: time-to-collision (TTC) error $e_\tau$ (\%, so a TTC twice too long or half as long both count as 100\%) and lateral velocity error $e_{v_2}$ (m\,s$^{-1}$). Runs where the network saw no expansion at that window (1.1\%) have no TTC error and are omitted from the left panel. Networks and layout as in \cref{fig:exp1-flow}.}
  \label{fig:exp1-inputs}
\end{figure}

The errors in what the planning module reads from the flow relate more closely to the outcome than EPE (\cref{fig:exp1-inputs}). Lateral velocity error is higher in collided runs for every network (median 0.25 vs 0.15 for OF, 0.30 vs 0.17 for SD and 0.20 vs 0.10\,m\,s$^{-1}$ for ST). The TTC error medians separate OF's outcomes (88\% vs 64\%) but only marginally SD's (56\% vs 53\%) and are reversed for ST (25\% vs 38\%). These medians combine all cases, however, and collisions come mostly from a few of them. Within each case, TTC error is higher in collided runs for all three networks (AUROC 0.54-0.58), and lateral velocity error separates ST's outcomes best (0.68), which suggests its few collisions arise mainly from the lateral estimate (Supplementary \cref{tab:auroc}). Unlike EPE and divergence error, these inputs also follow the differences between the networks. In avoided runs, ST has both the lowest TTC error (38\% against 53\% for SD and 64\% for OF) and lowest lateral velocity error (0.10 against 0.17 for SD and 0.15\,m\,s$^{-1}$ for OF) and collides in fewer scenarios. Nevertheless, the distributions still overlap, so these errors indicate which runs are likely to collide rather than determine the outcome.

\subsection{Reasons for Collisions.}

\begin{figure}[h]
  \centering
  \includegraphics[width=\columnwidth]{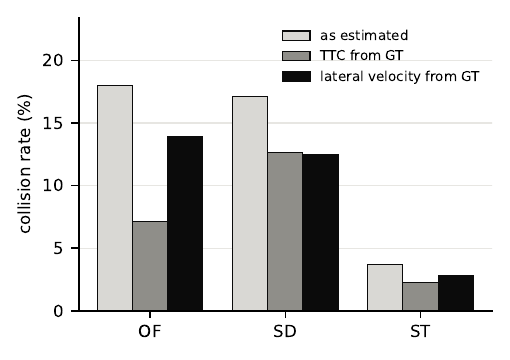}
  \caption{Collision rate (\% of scenarios) with the planning module's inputs as estimated by the network, with TTC taken from the ground truth (GT), and with lateral velocity taken from the GT. The other input keeps the network's estimate. Networks as in \cref{tab:collision-by-scenario}.}
  \label{fig:exp2-swap}
\end{figure}

Replacing one planning module input at a time with its ground-truth value while keeping the network's estimate of the other, shows where the collisions originate from (\cref{fig:exp2-swap}). Their contributions differ by network. For OF, correcting TTC alone lowers the collision rate from 18.0\% to 7.1\%, whereas correcting lateral velocity lowers it to only 13.9\%, so its failures are mainly misjudged TTCs. For SD, either correction has the same effect (17.1\% to 12.7\% and 12.5\%), so both inputs contribute equally. ST collides in only 3.7\% of scenarios, and either correction lowers this to 2-3\%. Outside S4 and S9, correcting TTC removes nearly all SNN collisions, whereas in S4 and S9, where the hazard is still crossing, correcting lateral velocity helps the most (Supplementary \cref{tab:grid-exp2-cases}). Correcting one input does not simply remove collisions, and some runs that avoided the hazard now collide (e.g. 75 new collisions for SD with TTC corrected, against 135 removed as seen in Supplementary \cref{tab:exp2-flips}). In these runs, the two errors happened to offset each other. The error in one input changed when or how the planning module acted, in a way that avoided the hazard despite the error in the other input. Correcting it likely removes that compensation and exposes the remaining error. The two errors therefore act jointly, and neither alone accounts for a network's collisions. Even with one input corrected, the SNNs still collide three to five and a half times as often as ST, so ST's lower collision rate holds whichever input is corrected.

\subsection{Controlled Flow Degradation}
\label{exp:controlled-flow-degr}

The previous experiments point to the planner's inputs, not overall flow accuracy, as the source of collisions. However, both rely on networks whose errors mix many causes. If EPE were a sufficient measure of perception quality, flow errors of equal EPE would be equally dangerous. We test this directly, without any network. We take the ground-truth flow and damage it in three controlled ways. We shrink the hazard's expansion by removing a percentage of the divergence from 5 - 50\%, add Gaussian noise with standard deviation $\sigma$ of 0.8 - 8.0px, and delay it by 2 - 20 windows, each at 10 equally spaced levels (further details in Supplementary \cref{sp:exp-design}). Then, we drive the oracle on the damaged flow over all scenarios in the dataset. For these experiments, errors are measured within the hazard mask and averaged over each run's windows, with each point plotted being the median across runs at that damage level.

\begin{figure}[h]
  \centering
  \includegraphics[width=\columnwidth]{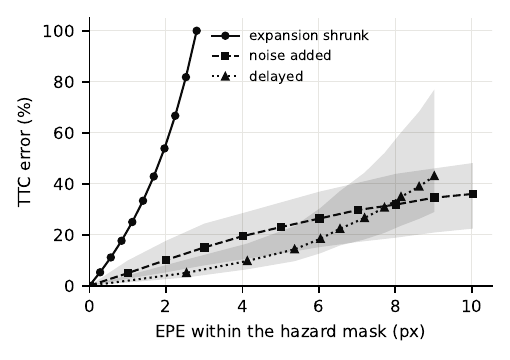}
  \caption{TTC error $e_\tau$ (\%) of the oracle driving on ground-truth flow damaged by the three variants, against endpoint error (EPE, px) on the hazard. Each point is the median across runs at one damage level for all 1,350 scenarios with the default planning module. Shaded: interquartile range over runs at each damage level. At each shrink level, every run has the same TTC error, $1/(1-s)-1$, so the \emph{expansion shrunk} line has zero width.}
  \label{fig:exp3-ttc}
\end{figure}

\begin{figure}[h]
  \centering
  \includegraphics[width=\columnwidth]{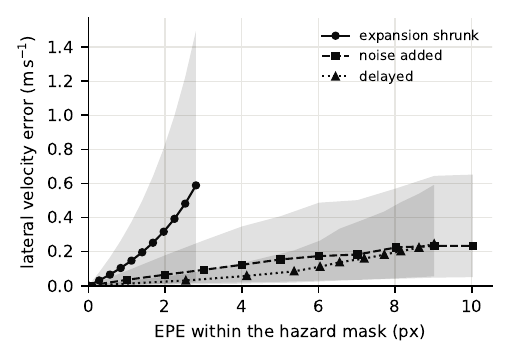}
  \caption{Lateral velocity error $e_{v_2}$ (m\,s$^{-1}$) against EPE (px) in the same setup as \cref{fig:exp3-ttc}. Shaded: interquartile range over runs at each damage level.}
  \label{fig:exp3-lateral}
\end{figure}

Equal EPE produces very different TTC errors depending on the type of damage (\cref{fig:exp3-ttc}). Shrinking the expansion is cheap in EPE but expensive in TTC. At 2.5\,px of EPE it already gives 82\% TTC error, against 5\% for delay, and removing half of the divergence costs only 2.8\,px of EPE yet doubles the estimated TTC, a 100\% TTC error. Delay and noise are the opposite, expensive in EPE but cheap in TTC. A field $n$ windows old holds the expansion of a hazard $nT_s$ earlier, so delay's TTC error grows in proportion to the delay, to 43\% at 20 windows and 9.0\,px. Noise costs more TTC error than delay below about 8\,px of EPE and less above it, reaching only 36\% at 10\,px, presumably because the TTC estimator fits one divergence to all of the hazard's pixels, which averages out independent noise on each pixel.

\begin{table*}[t]
\centering
\caption{Event-based datasets for optical flow and driving. To our knowledge, only ours combines staged
safety-critical encounters with dense flow ground truth that does not rely on CARLA's optical flow camera.}
\label{tab:dataset_comparison}
\scriptsize
\setlength{\tabcolsep}{2.2pt}
\newcolumntype{P}[1]{>{\raggedright\arraybackslash}p{#1}}
\begin{tabular}{@{}P{1.75cm} c c P{3.8cm} P{2.0cm} P{4.0cm} P{1.05cm} P{1.6cm}@{}}
\toprule
Dataset & Ref. & Type & Recording source & Sequences / scenes & How ground truth is obtained & Flow GT & Staged hazards \\
\midrule
MVSEC (2018)
  & \cite{zhu_multivehicle_2018} & Real
  & Stereo mDAVIS-346B ($346{\times}260$), VI-Sensor, Velodyne VLP-16 lidar, motion capture, GPS; on car, motorcycle, hexacopter and handheld rig
  & 14 seq.
  & Pose from motion capture, lidar SLAM or GPS; depth from lidar maps; flow later computed from depth and pose \cite{zhu_ev-flownet_2018}
  & Sparse & -- \\
DSEC (2021)
  & \cite{gehrig_dsec_2021} & Real
  & Stereo Prophesee Gen3.1 ($640{\times}480$), stereo FLIR RGB, Velodyne VLP-16 lidar, RTK GPS; on a car
  & 53 seq.\ 
  & Disparity from accumulated lidar with LIO-Mapping odometry; flow from that depth and odometry, at 10\,Hz \cite{gehrig_e-raft_2021}
  & Sparse & -- \\
EvTTC (2025)
  & \cite{sun_evttc_2025} & Real
  & $2{\times}$ Prophesee EVK4 ($1280{\times}720$), FLIR RGB, Livox HAP lidar, GNSS/INS on a car; DVXplorer on a 1:24-scale testbed
  & n/r (approaches at 20--60\,km/h)
  & TTC from relative depth and velocity; depth from projected lidar
  & -- & 5 Euro NCAP AEB scenario types \\
\midrule
MDR (2023)
  & \cite{luo_learning_2023} & Synth.
  & Blender-rendered indoor and outdoor scenes; events from v2e \cite{hu_v2e_2021}
  & 53 scenes, 86{,}000 samples
  & Flow rendered by the graphics engine
  & Dense & -- \\
BlinkVision (2024)
  & \cite{li_blinkvision_2025} & Synth.
  & Blender rendering of over 40K 3D models from 410 categories; events from DVS-Voltmeter \cite{lin_dvs-voltmeter_2022}
  & 143 seq.
  & Rendered flow, scene flow and point tracks
  & Dense & -- \\
EventScape (2021)
  & \cite{gehrig_combining_2021} & Synth.
  & CARLA \cite{dosovitskiy_carla_2017}; ESIM \cite{rebecq_esim_2018} applied to 500\,Hz rendered frames
  & 743 seq.
  & Depth and semantic segmentation from CARLA; vehicle controls logged
  & -- & -- \\
SEVD (2024)
  & \cite{aliminati_sevd_2024} & Synth.
  & CARLA; 6 ego and 4 fixed DVS views ($1280{\times}960$)
  & n/r (recordings of 2--30\,min)
  & CARLA optical flow, depth and segmentation cameras; bounding-box API
  & Dense$^{a}$ & -- \\
eCARLA-scenes (2024)
  & \cite{mansour_ecarla-scenes_2024} & Synth.
  & CARLA DVS ($260{\times}346$)
  & 31 seq.
  & CARLA optical flow camera at 25\,Hz, inverted to forward flow
  & Dense$^{a}$ & -- \\
CarlaEvent3D (2025)
  & \cite{wan_emotive_2025} & Synth.
  & CARLA high-frame-rate video converted with DVS-Voltmeter ($320{\times}960$)
  & 75 seq.\ (22{,}125 samples)
  & CARLA optical flow camera, re-encoded and converted to forward flow with depth and instance segmentation; motion in depth by depth warping
  & Dense$^{b}$ & -- \\
DVS-PedX (2026)
  & \cite{sakhai_dvs-pedx_2026} & Both
  & CARLA DVS ($240{\times}180$); JAAD \cite{rasouli_are_2017} dash-cam video converted with v2e \cite{hu_v2e_2021}
  & 198 sim.\ + 346 real
  & Frame-level crossing labels, generated automatically in simulation; from JAAD's published annotations for real clips
  & -- & Pedestrian crossings \\
\midrule
\textbf{Ours}
  & -- & Synth.
  & CARLA 0.9.13 DVS ($640{\times}480$), contrast thresholds set to give an event rate within $2{\times}$ of DSEC's
  & 1{,}350 scenarios
  & Flow from CARLA depth and logged poses: instance segmentation selects each moving actor's pixels, which move with that actor's rigid motion; the rest of the scene is static
  & Dense & 10 hazard encounter types \\
\bottomrule
\multicolumn{8}{@{}>{\raggedright\arraybackslash}p{\textwidth}@{}}{\scriptsize
n/r: not reported.
$^{a}$From CARLA's optical flow camera, which encodes each pixel's velocity projected to the image plane \cite{carla_docs_sensors} at 10-bit precision \cite{wan_emotive_2025}.
$^{b}$From CARLA's optical flow camera, re-encoded for higher precision and converted to forward flow \cite{wan_emotive_2025}.}
\end{tabular}
\end{table*}

As shown in \cref{fig:exp3-lateral}, the lateral estimate follows the same pattern. Shrinking leaves the hazard's sideways image motion untouched, yet its lateral velocity error grows fastest, reaching 0.59\,m\,s$^{-1}$ at 2.8\,px of EPE. The planning module converts sideways image motion into a speed using the predicted range to the hazard and this range comes from TTC. A TTC that is too long therefore inflates lateral velocity too. Noise and delay raise the lateral error only gradually, to about 0.24\,m\,s$^{-1}$ at 10 and 9\,px. A single error in the expansion thus corrupts both planning module inputs, while much larger errors that leave the expansion intact, such as noise and delay, affect them far less.

\begin{figure}[h]
  \centering
  \includegraphics[width=\columnwidth]{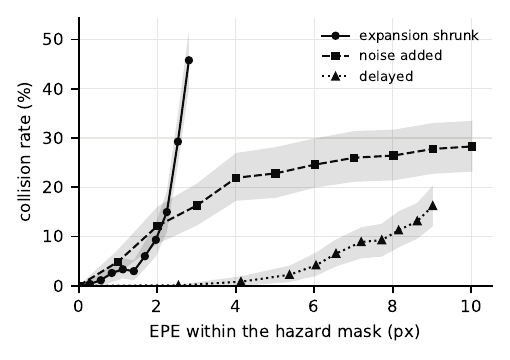}
  \caption{Collision rate (\% of scenarios) against EPE (px) in the same setup as \cref{fig:exp3-ttc}. Shaded: 95\% interval of the collision rate over resampled sites.}
  \label{fig:exp3-collision}
\end{figure}

\begin{figure}[h]
  \centering
  \includegraphics[width=\columnwidth]{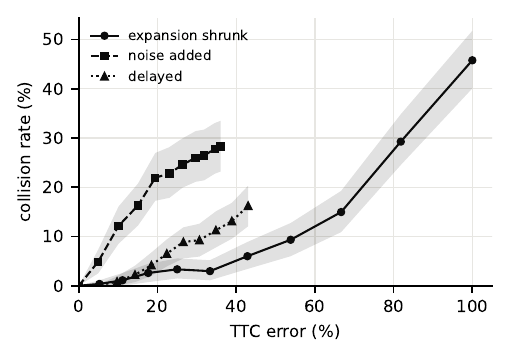}
  \caption{Collision rate (\% of scenarios) against the TTC error $e_\tau$ (\%) caused by the damage of \cref{fig:exp3-ttc}. Shaded as in \cref{fig:exp3-collision}.}
  \label{fig:exp3-collision-ttc}
\end{figure}

The consequences for safety follow the type of error rather than its EPE (\cref{fig:exp3-collision}). At 2.8\,px of EPE, shrunk expansion leads to collisions in 46\% of scenarios while noise at 3.0\,px of EPE leads to 16\%, and delay at 2.5\,px just 0.1\%. Shrinking shows a threshold. Collisions stay below 4\% until the TTC is about 33\% too long (\cref{fig:exp3-collision-ttc}), then rise steeply to 15\% at 67\% and 46\% at 100\%. TTC error alone does not predict the outcome either. Noise produces a 23\% collision rate at a median TTC error of 23\%, while shrinking produces only 3\% at 33\%. This suggests that errors which vary from window to window may disrupt the planning module's confirmation more than an error of similar size that is the same in every window. EPE is therefore a poor proxy for safety. What matters is how an error enters the planning module's inputs, through the expansion, not how large it is on average across the hazard. These results hold under ten other planning modules, each changing one constant (Supplementary \cref{tab:plan-grid,tab:grid-table2,tab:grid-table2-sd,tab:grid-table2-st,tab:grid-exp2,tab:grid-exp2-cases,tab:grid-exp3-shrink,tab:grid-exp3-noise,tab:grid-exp3-delay}).

\section{Related Works}
\label{rw}

\subsection{Optical Flow Networks.}
The three networks evaluated here \cite{cuadrado_optical_2023, tian_sdformerflow_2024, tian_sdformerflow_2024-1} belong to a line of optical flow estimators that began with frame-based models \cite{fischer_flownet_2015, teed_raft_2020} and now event-based models \cite{paredes-valles_taming_2023, liu_edcflow_2025, hamann_motion-prior_2025}. The interest in using SNNs for optical flow estimation is evidenced by a recent influx of works \cite{paredes-valles_unsupervised_2019, hagenaars_self-supervised_2021, ponghiran_event-based_2023, kosta_adaptive-spikenet_2023, cuadrado_optical_2023, tian_sdformerflow_2024, tian_sdformerflow_2024-1, sun_st-flownet_2025, zhang_event-based_2023} as well as hybrid SNN-ANN architectures \cite{lee_spike-flownet_2020}. 

\subsection{Event-based Datasets.}
\cref{tab:dataset_comparison} compares our dataset with real and synthetic event-based datasets for optical flow and driving. Real-world datasets such as DSEC \cite{gehrig_dsec_2021} cover driving in a variety of illumination conditions with ground truth, but they are limited in scale and do not contain hazard encounters, which are unsafe and impractical to stage on real roads. With the exception of DVS-PedX \cite{sakhai_dvs-pedx_2026}, which focuses on pedestrian crossings, these mostly record free driving. Our results show why staged encounters matter, the same network's collision rates range from 0.7\% to 53.3\% across encounter types (\cref{tab:collision-by-scenario}).

\subsection{Autonomous Vehicle Benchmarks.}
Driving benchmarks score a whole policy by the trajectory it plans, either open-loop against logged driving (nuScenes \cite{caesar_nuscenes_2020}), where ego speed and heading alone can match the human trajectory \cite{li_is_2024}; WOD-E2E \cite{xu_wod-e2e_2026}, or closed-loop in simulation (Bench2Drive \cite{jia_bench2drive_2024}, NeuroNCAP \cite{ljungbergh_neuroncap_2024}), so with camera or LiDAR input a failure cannot be attributed to perception, let alone event-based perception. Scenario generators such as ChatScene \cite{zhang_chatscene_2024} and Safe-Sim \cite{chang_safe-sim_2024} isolate the policy instead, but their adversarial encounters may be unavoidable for any perceiver. Our protocol isolates perception. The planning module is frozen, the manoeuvre is executed in a non-reactive replay as in NAVSIM \cite{dauner_navsim_2024}, and every encounter is avoidable with ground-truth flow, so each collision can be attributed to the flow network and traced to its TTC and lateral velocity errors (\cref{fig:exp2-swap}).
\section{Conclusion}
Ranking flow networks by their average pixel error assumes every error matters equally to the vehicle. Our results show that it does not. A planning module reads only a few quantities from the flow on a hazard, how fast it is approaching and how fast it is moving sideways, and both depend on how the flow expands and shifts over the hazard. Errors in that structure decide whether the vehicle reacts in time but errors elsewhere in the field, however large, barely matter. The controlled damage made this concrete, a slight, consistent underestimate of the hazard's expansion costing under 3\,px of EPE proved far more dangerous than noise or delay of several times its pixel error, and noise caused more collisions than its TTC error alone would suggest, so errors that vary from one window to the next may be particularly harmful. 

For optical flow networks intended for autonomous driving, this changes what should be measured. Alongside EPE, benchmarks should report the error in divergence and lateral velocity. A number of directions remain open. Are errors that vary from window to window more harmful than consistent errors of the same size, as the controlled damage suggests? Extending our protocol to closed-loop evaluations, in which the events the vehicle observes change with its own actions, would test whether these findings hold once the vehicle's reactions feed back into what they perceive. Finally, our offline protocol does not credit the latency and energy benefits claimed for SNNs. Measuring these, with networks that differ only in neuron model, would show whether spiking computation itself benefits driving outcomes.

The code regenerates the dataset's scenarios, reproduces all results, and can easily be extended to new scenarios, DVS settings and vehicle parameters. It can be found at https://doi.org/10.5281/zenodo.24973638.
\section{Acknowledgements}

The computations described in this paper were performed using the University of Birmingham's BlueBEAR HPC service, which provides a High Performance Computing service to the University's research community. See http://www.birmingham.ac.uk/bear for more details.
\bibliographystyle{IEEEtran}
\bibliography{main}
\clearpage
\twocolumn[{
  \centering
  {\Large\bfseries Supplementary Material\par}
  \vspace{1.5em}
  \captionsetup{type=table}
  \caption{Network details.}
  \label{tab:network-details}
  \begin{tabular}{@{}lccccc@{}}
    \toprule
    Network & Type & Neuron Type & Surrogate Gradient & Num. of Params (M) & Training Resolution \\
    \midrule
    OF\_EV\_SNN & SNN & IF & Sigmoid & 1.2 & $640{\times}480$ \\
    STTFlowNet-en4 & ANN & -- & -- & 57.5 & $640{\times}480$ \\
    SDformerFlow-SPE-QK-s10-c2 & SNN & PSN & Arctan & 54.9 & $288{\times}384$ \\
    \bottomrule
  \end{tabular}
  \vspace{1.5em}
}]

\section{Training  Details}
\label{sp:training}
The two SNNs differ in neuron model and in size. OF uses stateless Integrate-and-Fire (IF) neurons that keep no state between time steps, capturing the temporal structure instead with 3D convolutions over the input's time bins. Conversely, SD uses Parallel Spiking Neurons (PSN) \cite{fang_parallel_2023} designed to maximise the use of temporal information available. Both models were built using the SpikingJelly framework \cite{fang_spikingjelly_2023}. OF was designed for neuromorphic deployment, where parameter count is the binding constraint, and has 1.2\,M parameters against around 55\,M for the two transformer-based models. In the submission results for the DSEC benchmark, it has an EPE of 1.707 averaged over all test sequences, slightly higher than that of SD which is 1.602. ST, however, has a better EPE of 0.997.

OF was trained using the DSEC dataset \cite{gehrig_dsec_2021} and fine-tuned on the MVSEC dataset \cite{zhu_multivehicle_2018} whilst SD and ST were trained on DSEC for its benchmark and on the MDR dataset \cite{luo_learning_2023} for evaluation on MVSEC. The SD and ST GitHub page does however provide code for training their models on either DSEC or MDR \cite{tian_sdformerflow_2024, tian_sdformerflow_2024-1}. The original test results of OF \cite{cuadrado_optical_2023}, and the checkpoints named STTFlowNet\_en4, and SDformerFlow-SPE-QK-s10-c2 \cite{tian_sdformerflow_2024, tian_sdformerflow_2024-1} were reproduced for the DSEC validation splits, where the method of splitting the publicly available DSEC training sequences into a smaller training and test set was replicated. The GitHub repository for OF \cite{cuadrado_optical_2023} provides checkpoints and evaluation results were reproduced. For SD \cite{tian_sdformerflow_2024, tian_sdformerflow_2024-1}, code for retraining and evaluating their models on DSEC is available. Their repository's training configurations, 60 epochs for SDformerFlow-SPE-QK-s10-c2 and 100 for STTFlowNet\_en4, were repeated and the results reported in the original paper were reproduced. No further fine-tuning of the models on additional data, such as through the introduction of MVSEC sequences, was used to ensure the models remained tailored to the driving data. Network details are given in \cref{tab:network-details}. Nvidia A100 GPUs were used for training and inference.

\section{Ground Truth Data}
\label{sp:ground-truth-data}

In five steps, we compute ground-truth flow for each window $[t_a, t_b]$, with $t_b = t_a + 100\,\mathrm{ms}$. Throughout this section, subscripts $a$ and $b$ are used to denote values at the start time $t_a$ and end time $t_b$.

\subsection{Inputs.}
At $t_a$, a depth map $Z(\mathbf{p})$ from CARLA's depth camera \cite{carla_docs_sensors} and an instance-segmentation map, which gives each actor's pixel mask $\mathcal{M}$, are rendered from the event camera's pose. At $t_a$ and $t_b$, the ego's position on the ground plane $\mathbf{e} = (e_x, e_y, 0)$ and heading $\psi$, and each moving actor's, including the hazard's, 3D position $\mathbf{q}$ and heading $\phi$ are logged. The camera has focal length $f$, principal point $(c_x, c_y)$, and offset $\mathbf{t}_c$ from the ego origin. Each actor's instance ID is found by projecting its 3D bounding box into the camera and taking the ID that most often fills it, over the windows in which the box overlaps no other actor's.

\subsection{Back-projection.}
Each pixel $\mathbf{p} = (x, y)$ is lifted to a 3D point in the camera frame (forward, right, up) using its depth, then transformed into the world frame using the ego pose:
\begin{equation}
  \mathbf{P}(\mathbf{p}) = \mathbf{R_z}(\psi_a)\left( Z(\mathbf{p}) \begin{bmatrix} 1 \\ (x - c_x)/f \\ -(y - c_y)/f \end{bmatrix}
  + \mathbf{t}_c \right) + \mathbf{e}_a ,
\end{equation}
where $\mathbf{P}(\mathbf{p})$ is the world position, at $t_a$, of the scene point seen at pixel $\mathbf{p}$, and $\mathbf{R_z}(\theta)$ denotes a rotation by $\theta$ about the vertical axis.

\subsection{Scene motion.}
The points of each moving actor move rigidly with it. They are rotated by its change in heading $\Delta\phi = \phi_b - \phi_a$ about $\mathbf{q}$ and translated with it. All other points are static:
\begin{equation}
  \mathbf{P}'(\mathbf{p}) =
  \begin{cases}
    \mathbf{R_z}(\Delta\phi)\,(\mathbf{P}(\mathbf{p}) - \mathbf{q}_a) + \mathbf{q}_b, & \mathbf{p} \in \mathcal{M},\\
    \mathbf{P}(\mathbf{p}), & \text{otherwise,}
  \end{cases}
\end{equation}
where $\mathbf{P}'(\mathbf{p})$ is the world position of that same point at $t_b$.

\subsection{Re-projection.}
The point $\mathbf{P}'(\mathbf{p})$ is transformed into the camera frame at $t_b$ and projected:
\begin{gather}
  \mathbf{X}'(\mathbf{p}) = \mathbf{R_z}(\psi_b)^{\top}\big(\mathbf{P}'(\mathbf{p}) - \mathbf{e}_b\big) - \mathbf{t}_c,\\
  \mathbf{p}'(\mathbf{p}) = \begin{bmatrix} c_x + f X'_2 / X'_1 \\ c_y - f X'_3 / X'_1 \end{bmatrix},
\end{gather}
where $(X'_1, X'_2, X'_3)$ are the point's forward, right and up coordinates in the camera frame at $t_b$.

\subsection{Flow and validity.}
The flow is the pixel displacement over the window,
\begin{equation}
    \mathbf{F}^{\mathrm{gt}}(\mathbf{p}) = \mathbf{p}'(\mathbf{p}) - \mathbf{p},
\end{equation}
and a pixel is valid if $0.5 < Z(\mathbf{p}) < 200$\,m and $X'_1 > 0.5$\,m, margins chosen so that the lower limit falls within the ego's own bonnet, excluding only the ego and points behind the camera, and the upper limit falls beyond every hazard but below the depth camera's 1\,km maximum \cite{carla_docs_sensors}, excluding only the sky and distant background. Invalid pixels are excluded from evaluation.

\section{Autonomous Vehicle Model}
\label{sp:av-model}


The lateral quantities used in \cref{sp:av-model-sense,sp:av-model-plan} use the image frame (positive = to the ego vehicle's right, $+x$ in px) whilst \cref{sp:av-model-act} uses the kinematic bicycle model frame (positive = to the ego vehicle's left, $+Y$, positive steer turns left). All networks predict flow over a window $T_w=100$\,ms, at a slide of $T_s=20$\,ms.

\subsection{Sense}
\label{sp:av-model-sense}

\subsubsection{Input event representation.} 
Each window $n$ spans $T_w$ from $t_a$ and contains events $i = (x_i, y_i, t_i, \mathrm{pol}_i)$: pixel coordinates, timestamp and polarity ($\mathrm{pol}_i = 1$ for ON, $0$ for OFF). Each network converts a window's events into a tensor $E^{(n)}$ of $B$ temporal bins over the $H \times W = 480\times640$ sensor, with $E^{(n)}_j$ denoting bin $j$ (counting from 0).

OF counts events in $B = 11$ bins of width $\Delta t = T_w/B$, separately for each of $C = 2$ polarity channels ($c = 0$ ON, $c = 1$ OFF): 
\begin{equation}
    E\in\mathbb{Z}_{\geq 0}^{B\times C\times H\times W},
\end{equation}
\begin{equation}
    b_i=\operatorname{clip}\!\left(\left\lfloor \frac{t_i-t_a}{\Delta t}\right\rfloor,0,B-1\right),
\end{equation}
where event $i$ adds one count to bin $b_i$ of its polarity's channel at its pixel $(x_i, y_i)$. Its input for window $n$ concatenates, along the bin axis, the last 10 bins of window $n-1$, which starts $T_s$ earlier, with the 11 bins of window $n$, giving 21 bins:
\begin{equation}
\begin{aligned}
    \mathbf{x}_{\mathrm{in}}^{(n)} &= \big[\,E^{(n-1)}_{1},\dots,E^{(n-1)}_{10},\;E^{(n)}_{0},\dots,E^{(n)}_{10}\,\big]\\
            &\in \mathbb{Z}_{\geq 0}^{21\times C\times H\times W}.
\end{aligned}
\end{equation}

SD and ST both use a signed voxel grid of $B=10$ bins per window, interpolated linearly in time:
\begin{equation}
    E[b,y,x]=\sum_i s_i\,\Lambda(x_i-x)\,\Lambda(y_i-y)\,\Lambda(\hat t_i-b),
\end{equation}
where $\Lambda(\xi)=\max(0,1-|\xi|)$, $s_i=2\,\mathrm{pol}_i-1$ is the event's sign, and
\begin{equation}
    \hat t_i=\frac{(B-1)(t_i-t_{\mathrm{first}})}{t_{\mathrm{last}}-t_{\mathrm{first}}}
\end{equation}
rescales its timestamp between the window's first and last events, $t_{\mathrm{first}}$ and $t_{\mathrm{last}}$. SD takes the current window's grid, split into its positive and negative parts, $\max(E,0)$ and $\max(-E,0)$, and min-max normalised over its non-zero cells. ST takes the previous and current windows' grids, unsplit and not normalised:
\begin{equation}
    \mathbf{x}_{\mathrm{in}}^{(n)}=\big[\,E^{(n-1)},\;E^{(n)}\,\big]\in\mathbb{R}^{20\times H\times W}.
\end{equation}

The inputs are therefore $(21,2,H,W)$ for OF, $(10,2,H,W)$ for SD, and $(20,H,W)$ for ST. All models output the pixel displacement over the current window, $\hat F\in\mathbb{R}^{2\times H\times W}$, with horizontal component $\hat F_x=\hat F[0]$ and vertical component $\hat F_y=\hat F[1]$.

\subsubsection{Affine flow fit.} The hazard's mask $\mathcal{M}_{\mathrm{h}}$ is the mask of the hazard, identified by its recorded instance ID (\cref{sp:ground-truth-data}). Over its $N$ pixels $(x_k, y_k)$, $k=1,\dots,N$, with centroid $(\bar x,\bar y)$, each flow component is fitted as an affine function:
\begin{equation}
\begin{aligned}
    \hat F_x(x,y)&=\gamma_{x,0}+\gamma_{x,1}(x-\bar x)+\gamma_{x,2}(y-\bar y),\\
    \hat F_y(x,y)&=\gamma_{y,0}+\gamma_{y,1}(x-\bar x)+\gamma_{y,2}(y-\bar y),
\end{aligned}
\end{equation}
so $\gamma_{x,1}=\partial \hat F_x/\partial x$ and $\gamma_{y,2}=\partial \hat F_y/\partial y$. Let $\mathbf{f}_x\in\mathbb{R}^N$ hold $\hat F_x$ at the mask pixels and $\mathbf{D}\in\mathbb{R}^{N\times3}$ have rows $[1,\;x_k-\bar x,\;y_k-\bar y]$. Starting from the ordinary least-squares fit, a Huber iteratively reweighted least-squares fit runs for a fixed 12 iterations, more than enough for the weights to converge (shown for $\hat F_x$; $\hat F_y$ is analogous):
\begin{equation}
    r=\mathbf{f}_x-\mathbf{D}\,\gamma_x,
\end{equation}
\begin{equation}
    s=1.4826\,\operatorname{median}\lvert r-\operatorname{median}(r)\rvert,
\end{equation}
\begin{equation}
    \omega_k=\begin{cases}1, & |r_k|/s\le\kappa\\ \kappa s/|r_k|, & \text{otherwise}\end{cases},
\end{equation}
\begin{equation}
    \gamma_x=(\mathbf{D}^{\top}\mathbf{\Omega} \mathbf{D}+\lambda \mathbf{I})^{-1}\mathbf{D}^{\top}\mathbf{\Omega}\,\mathbf{f}_x,
\end{equation}
\begin{equation}
    \operatorname{Cov}(\gamma_x)=(\mathbf{D}^{\top}\mathbf{\Omega} \mathbf{D}+\lambda I)^{-1}s^{2},
\end{equation}
where $r$ is the residual vector, $\gamma_x=(\gamma_{x,0},\gamma_{x,1},\gamma_{x,2})$, $\mathbf{\Omega}=\operatorname{diag}(\omega_1,\dots,\omega_N)$, $\mathbf{I}$ is the $3\times3$ identity and $\lambda=10^{-9}$ is a negligible ridge that keeps the matrix invertible. The Huber weights make the fit robust to outlying flow vectors in the mask (background pixels, occlusion boundaries, noise). The factor $1.4826 = 1/\Phi^{-1}(0.75)$, where $\Phi$ is the standard normal cumulative distribution function, scales the median absolute deviation to equal the standard deviation for Gaussian residuals, and $\kappa=1.345$ is the conventional Huber tuning constant. The covariance of the final fit gives the confidence below.

\subsubsection{Time-to-contact.} A scene point at rightward offset $X$ and depth $Z$ in the camera frame projects to column $x = fX/Z + c_x$. With $\tilde x = x - c_x$, its image velocity is
\begin{equation}
    \dot x=\frac{f\dot X}{Z}-\frac{\tilde x\,\dot Z}{Z},
\end{equation}
where the second, looming, term contributes $-\dot Z/Z$ per second to both $\partial \hat F_x/\partial x$ and $\partial \hat F_y/\partial y$. As the flow is measured per window of length $T_w$, the divergence of the affine fit is $\operatorname{div}=\gamma_{x,1}+\gamma_{y,2}=-2T_w\dot Z/Z$, so $2T_w/\operatorname{div}=-Z/\dot Z$ is the time to contact $\tau$ of \cref{eq:TTC}, from which \cref{eq:hazard-dist} gives the distance $z$. The first term, the hazard's own image motion, gives its lateral velocity below.

\subsubsection{Confidence.} Treating the two fits as independent, the divergence's standard error is
\begin{equation}
    \mathrm{se}_{\mathrm{div}}=\sqrt{\operatorname{Var}(\gamma_{x,1})+\operatorname{Var}(\gamma_{y,2})},
\end{equation}
taken from the diagonals of $\operatorname{Cov}(\gamma_x)$ and $\operatorname{Cov}(\gamma_y)$, and the confidence is
\begin{equation}
    \mathrm{conf}=\operatorname{clip}\!\left(\frac{\mathrm{snr}}{\mathrm{snr}_{\mathrm{ref}}},0,1\right),
    \qquad
    \mathrm{snr}=\frac{\operatorname{div}}{\mathrm{se}_{\mathrm{div}}},
\end{equation}
with $\mathrm{snr}_{\mathrm{ref}}=30$, so that the planning module's threshold of $\mathrm{conf}>0.5$ (see \cref{tab:plan-params}) requires the divergence to exceed 15 times its standard error. $\mathrm{conf}=0$ unless $\operatorname{div}>0$ and the mask has at least 400 pixels, large enough for a stable fit, with a standard deviation of at least 3 pixels in both $x$ and $y$, which excludes thin masks across which a gradient is poorly determined.

\subsubsection{Hazard lateral velocity.} Subtracting the looming term at the centroid, $\tilde x_c\operatorname{div}/2$ with $\tilde x_c=\bar x-c_x$, from the fitted flow there, $\gamma_{x,0}$, leaves the hazard's own image motion, which gives its bearing rate
\begin{equation}
    \dot\beta_{\mathrm{self}}=\frac{\gamma_{x,0}-\tilde x_c\,\operatorname{div}/2}{f\,T_w}=\frac{\dot X}{Z},
\end{equation}
and, through \cref{eq:hazard-lat-velocity}, its lateral velocity $v_2$ relative to the ego, positive to the right. For a crossing hazard, $v_2$ is read as the hazard's speed along its own route, taken as perpendicular to the ego's route. It is estimated from a single window, so it follows the hazard through changes of heading (a lane change, a turn or a swerve) as they appear in the flow.

\subsubsection{Mask geometry (oracle).} The bearings of the hazard's left and right edges, $\beta_{\mathrm{lo}}$ and $\beta_{\mathrm{hi}}$ respectively, positive to the right, come from the leftmost and rightmost columns, $x_{\min}$ and $x_{\max}$, of $\mathcal{M}_{\mathrm{h}}$:
\begin{equation}
    (\beta_{\mathrm{lo}},\beta_{\mathrm{hi}})=\left(\arctan\frac{x_{\min}-c_x}{f},\;\arctan\frac{x_{\max}-c_x}{f}\right).
\end{equation}

\subsubsection{Recorded state.} Only $\tau$, $\mathrm{conf}$ and $v_2$ are derived from the flow. The hazard's speed $v_f$ and deceleration $a_f$ along the ego's heading, the relation between the two routes (crossing, same direction, or oncoming), and the positions and speeds of other road users are taken from the simulator's recorded state, identically for every driver.

The sense layer passes $\{\tau,\mathrm{conf},v_2\}$ from the flow, $(\beta_{\mathrm{lo}},\beta_{\mathrm{hi}})$ from the mask, and $\{v,v_f,a_f\}$ from the recorded state, to the plan layer.

\subsubsection{Error measures.} A network's predicted flow is scored over the hazard's mask by its endpoint error,
\begin{equation}
    \mathrm{EPE}=\frac{1}{|\mathcal{M}_{\mathrm{h}}|}\sum_{\mathbf{p}\in\mathcal{M}_{\mathrm{h}}}\big\lVert\hat{\mathbf{F}}(\mathbf{p})-\mathbf{F}^{\mathrm{gt}}(\mathbf{p})\big\rVert_2,
\end{equation}
in pixels per window. Applying the same fit and estimates to the ground-truth flow $\mathbf{F}^{\mathrm{gt}}$ over the same mask gives $\operatorname{div}_{\mathrm{GT}}$, $\tau_{\mathrm{GT}}$ and $v_{2,\mathrm{GT}}$, against which the network's estimates are scored by
\begin{equation}
    e_{\operatorname{div}}=\frac{|\operatorname{div}-\operatorname{div}_{\mathrm{GT}}|}{T_w},
\end{equation}
\begin{equation}
    e_\tau=\max\!\left(\frac{\tau}{\tau_{\mathrm{GT}}},\frac{\tau_{\mathrm{GT}}}{\tau}\right)-1,
\end{equation}
\begin{equation}
    e_{v_2}=|v_2-v_{2,\mathrm{GT}}|,
\end{equation}
in s$^{-1}$, as a fraction (reported in \%), and in m\,s$^{-1}$ respectively. $e_\tau$ counts a TTC twice too long and one half as long equally, and is undefined when either TTC is infinite.

\subsection{Plan}
\label{sp:av-model-plan}

The ego (route $r_1$) approaches the hazard (route $r_2$). The two routes are related in one of three ways, each with its own RSS rules: crossing (S1, S4, S6, S9) at $r_1\cap r_2$, same direction (S2, S3, S7, S8, S10) or oncoming (S5). The planning module's constants are listed in \cref{tab:plan-params}. The response time $\rho$ is the full hazard reveal-to-actuation time: $n_d+m-1=10$ slides of $T_s$ to confirm, plus one window $T_w$ to accumulate and $t_{\mathrm{lat}}$ to actuate. Here $n_d=T_w/T_s=5$ is the number of slides after which two windows share no events, and $m=(k_{\mathrm{conf}}-1)\,n_d+1=6$ is the number of consecutive hazard windows needed for $k_{\mathrm{conf}}$ independent confirmations.

\begin{table}[ht]
  \centering
  \small
  \begin{tabular}{@{}lll@{}}
    \toprule
    Symbol & Value & Meaning \\
    \midrule
    $a_{\max,\mathrm{accel}}$                & 3.0\,m\,s$^{-2}$ & max.\ longitudinal acceleration \\
    $a_{\min,\mathrm{brake}}$                & 4.0\,m\,s$^{-2}$ & min.\ (proper-response) braking \\
    $a_{\max,\mathrm{brake}}$                & 8.0\,m\,s$^{-2}$ & max.\ braking \\
    $a_{\mathrm{brake}}$                     & 6.0\,m\,s$^{-2}$ & straight-line braking \\
    $a^{\mathrm{lat}}_{\max,\mathrm{accel}}$ & 4.0\,m\,s$^{-2}$ & max.\ lateral acceleration \\
    $a^{\mathrm{lat}}_{\min,\mathrm{brake}}$ & 2.0\,m\,s$^{-2}$ & min.\ lateral braking \\
    $\mu_{\mathrm{lat}}$                     & 0.5\,m           & lateral margin (RSS Lemma~4) \\
    $\rho$                                   & 0.35\,s          & response time \\
    $t_{\mathrm{lat}}$                       & 0.05\,s          & actuation latency \\
    $v_{\mathrm{stopped}}$                   & 0.2\,m\,s$^{-1}$ & hazard treated as stopped \\
    $v_{\mathrm{settled}}$                   & 0.5\,m\,s$^{-1}$ & hazard settled laterally \\
    $v_{\mathrm{pass}}$                      & 2.0\,m\,s$^{-1}$ & min.\ speed after a swerve \\
    $\tau_{\max}$                            & 10\,s            & closing horizon \\
    $k_{\mathrm{conf}}$                      & 2                & confirmations required \\
    $\mathrm{conf}_{\min}$                   & 0.5              & min.\ confidence \\
    \bottomrule
  \end{tabular}
    \caption{Default planning module constants. The braking limits follow the RSS reference implementation \cite{gassmann_towards_2019}, the lateral acceleration limit lies within the kinematic bicycle model's validity range \cite{polack_kinematic_2017}, $\rho=(k_{\mathrm{conf}}+1)\,T_w+t_{\mathrm{lat}}$ is the ego's own delay from first seeing the hazard to acting on it, as RSS defines it, and the remaining values are plausible values for a passenger car.}
  \label{tab:plan-params}
\end{table}

\subsubsection{Longitudinal distance.} The RSS safe longitudinal distance depends on the route relation. For the same direction it is RSS Lemma~2 \cite{shalev-shwartz_formal_2018}, given in \cref{eq:rss-lon}, and for crossing routes the same with $v_f=0$. For oncoming traffic it is Lemma~3, in which both vehicles respond and brake towards each other:
\begin{equation}
\begin{aligned}
    d_{\min,\mathrm{lon}}=\;&\frac{v+v_\rho}{2}\,\rho+\frac{v_\rho^{2}}{2a_{\min,\mathrm{brake}}}\\
    &+\frac{|v_f|+v_{f,\rho}}{2}\,\rho+\frac{v_{f,\rho}^{2}}{2a_{\min,\mathrm{brake}}},
\end{aligned}
\end{equation}
where $v_{f,\rho}=|v_f|+\rho\,a_{\max,\mathrm{accel}}$ is the hazard's speed after the response time, the counterpart of the ego's $v_\rho$.

\subsubsection{Lateral danger.} The hazard's lateral edges come from the mask's angular extent at the perceived range, $y_{\mathrm{lo}}=z\tan\beta_{\mathrm{lo}}$ and $y_{\mathrm{hi}}=z\tan\beta_{\mathrm{hi}}$. For crossing routes (RSS Def.~14 \cite{shalev-shwartz_formal_2018}), its near edge is predicted once it has advanced along $r_2$, $\hat y_{\mathrm{lo}}=y_{\mathrm{lo}}-d_{\mathrm{route}}(v_r)$, where $v_r=\max(0,-v_2)$ is its speed towards the ego's route and $d_{\mathrm{route}}$ its predicted advance (RSS Def.~11),
\begin{equation}
    d_{\mathrm{route}}(v_r)=\frac{v_r+v_{r,\rho}}{2}\,\rho+\frac{v_{r,\rho}^{2}}{2a_{\min,\mathrm{brake}}},
\end{equation}
where $v_{r,\rho}=v_r+\rho\,a_{\max,\mathrm{accel}}$. The situation is laterally dangerous if $\hat y_{\mathrm{lo}}-w-d_{\mathrm{lat,stop}}(0)<\mu_{\mathrm{lat}}$, where $w$ is the ego half-width and
\begin{equation}
    d_{\mathrm{lat,stop}}(v_{\mathrm{lat}})=\frac{|v_{\mathrm{lat}}|+v_{\mathrm{lat},\rho}}{2}\,\rho+\frac{v_{\mathrm{lat},\rho}^{2}}{2a^{\mathrm{lat}}_{\min,\mathrm{brake}}},
\end{equation}
where $v_{\mathrm{lat},\rho}=|v_{\mathrm{lat}}|+\rho\,a^{\mathrm{lat}}_{\max,\mathrm{accel}}$.

For same direction and oncoming traffic, the situation is laterally dangerous when the lateral gap between the ego's footprint and the hazard's extent $[y_{\mathrm{lo}},y_{\mathrm{hi}}]$ is below the RSS Lemma~4 distance. With car~1 the vehicle on the left and lateral velocities $v^{\mathrm{lat}}_i$ positive to the right, each car's lateral travel during the response and its subsequent braking is, for $i\in\{1,2\}$,
\begin{equation}
    d_i=\frac{v^{\mathrm{lat}}_i+v^{\mathrm{lat}}_{i,\rho}}{2}\,\rho+\frac{v^{\mathrm{lat}}_{i,\rho}\,\lvert v^{\mathrm{lat}}_{i,\rho}\rvert}{2a^{\mathrm{lat}}_{\min,\mathrm{brake}}},
\end{equation}
where $v^{\mathrm{lat}}_{1,\rho}=v^{\mathrm{lat}}_1+\rho\,a^{\mathrm{lat}}_{\max,\mathrm{accel}}$ and $v^{\mathrm{lat}}_{2,\rho}=v^{\mathrm{lat}}_2-\rho\,a^{\mathrm{lat}}_{\max,\mathrm{accel}}$ (each accelerating towards the other), and the RSS Lemma~4 distance is
\begin{equation}
    d_{\min,\mathrm{lat}}=\mu_{\mathrm{lat}}+\big[d_1-d_2\big]_+ .
\end{equation}
For a hazard at rest along the ego's heading ($|v_f|<v_{\mathrm{stopped}}$), only the ego's lateral response counts. For these two relations the planning module is triggered only while the ego is closing on the hazard, $0<\tau\le\tau_{\max}$; for a braking lead vehicle, $\tau$ is recomputed with its deceleration $a_f$.

\subsubsection{Longitudinal danger (RSS Defs. 16-17).} For crossing routes, the pair is longitudinally safe if any of the following hold: (i) the hazard is predicted to stop before reaching the ego's path, widened by the ego's lateral reach $d_{\mathrm{lat,stop}}(0)$; (ii) the hazard is in front (Def.~16) and the ego can stop short,
\begin{equation}
    z>v\rho+\frac{v^{2}}{2a_{\max,\mathrm{brake}}};
\end{equation}
or (iii) the arrival windows $[t_{i,\min},t_{i,\max}]$ at $r_1\cap r_2$ are disjoint (Def. 17, condition 3). For the same direction and oncoming traffic, the pair is longitudinally dangerous when $z<d_{\min,\mathrm{lon}}$. Following RSS Def. 9, the situation is dangerous if it is both longitudinally and laterally dangerous, but this verdict is only recorded: by the time the longitudinal half holds, the ego can no longer stop. The decision logic below is instead triggered by lateral danger alone (for the same direction and oncoming traffic, while closing, as above), denoted $\mathrm{TRIGGERED}[n]$.

\subsubsection{Hazard compliance (RSS Def. 13).} Compliance depends on the route relation. With $\dot v_2[n]=\big(|v_2[n]|-|v_2[n-n_d]|\big)/T_w$ the change in the hazard's lateral speed over a window, a crossing hazard is compliant at window $n$ if
\begin{equation}
    \begin{cases}
        d_{\mathrm{lat,gap}}\ge\mu_{\mathrm{lat}}, & |v_2[n]|\le v_{\mathrm{stopped}},\\
        \dot v_2[n]\le-a^{\mathrm{lat}}_{\min,\mathrm{brake}}, & \text{otherwise},
    \end{cases}
\end{equation}
where $d_{\mathrm{lat,gap}}=\max(0,\hat y_{\mathrm{lo}}-w)$ is the gap between the hazard's predicted near edge and the ego's footprint. A stopped hazard must have left a safe gap, and a moving one must be braking laterally. Comparing with window $n-n_d$, which shares no events with window $n$, makes the change in $v_2$ an independent measurement. An oncoming hazard is compliant while it stays outside the ego's lane. A hazard travelling in the same direction is never treated as compliant, since the ego, as the rear vehicle, is responsible for keeping the safe distance itself.

\subsubsection{Decision logic.} With $k_{\mathrm{conf}}$ and $\mathrm{conf}_{\min}$ from \cref{tab:plan-params}, a hazard is detected at window $n$ and confirmed if
\begin{equation}
\begin{aligned}
    \mathrm{HAZARD}[n]=\;&\mathrm{TRIGGERED}[n]\\
    &\wedge(\mathrm{conf}_n>\mathrm{conf}_{\min})\\
    &\wedge\neg\mathrm{COMPLIANT}[n],
\end{aligned}
\end{equation}
\begin{equation}
\begin{aligned}
    \mathrm{CONFIRMED}[n]\Leftrightarrow\;&\mathrm{HAZARD}[n']\\
    &\forall\, n'\in[n-m+1,\,n],
\end{aligned}
\end{equation}
that is, over $m$ consecutive windows spanning $k_{\mathrm{conf}}$ independent confirmations. For crossing routes, $\mathrm{HAZARD}[n]$ also requires an earlier estimate of $v_2$ to compare against, so that compliance can be evaluated, and once the hazard has been judged non-compliant it remains so until $\mathrm{TRIGGERED}$ lapses. The planning module then commits once to a single manoeuvre, at the first confirmed window
$n$ at which either
\begin{equation}
\begin{aligned}
    \mathrm{SWERVE}[n]\Leftrightarrow\;&\exists\,\text{legal manoeuvre}\\
    &\wedge\;y_{\mathrm{lo}}<w\;\wedge\;y_{\mathrm{hi}}>-w\\
    &\wedge\;|v_2[n]|<v_{\mathrm{settled}}\\
    &\wedge\;\big(|v_f|<v_{\mathrm{stopped}}\\
    &\qquad\vee\;a_f\ge a_{\min,\mathrm{brake}}\big),
\end{aligned}
\end{equation}
that is, a legal manoeuvre exists and the hazard is in the ego's path, no longer moving sideways, and stopped or braking hard, or
\begin{equation}
    \mathrm{RSS}[n]\Leftrightarrow z\le d_{\min,\mathrm{lon}},
\end{equation}
the gap has closed to the safe distance at which the RSS proper response must begin. At a $\mathrm{SWERVE}$ window the least-effort legal manoeuvre is executed. At an $\mathrm{RSS}$ window it is executed if one exists, otherwise the ego brakes in a straight line at $a_{\mathrm{brake}}$. Once committed, the manoeuvre is not revised.

\subsubsection{Least-effort evasive manoeuvre (RSS Def. 12).} For a candidate longitudinal acceleration $a_{\mathrm{lon}}$, with closing speed $c=v-v_f$, the time left to manoeuvre after the response delay is $T$:
\begin{equation}
    t_{\mathrm{stop}}=\frac{v}{|a_{\mathrm{lon}}|},
\end{equation}
\begin{equation}
    T_{\mathrm{eff}}=\frac{-c+\sqrt{c^{2}+2a_{\mathrm{lon}}z}}{a_{\mathrm{lon}}},
\end{equation}
\begin{equation}
    T=\min(T_{\mathrm{eff}},t_{\mathrm{stop}})-\rho,
\end{equation}
with $T_{\mathrm{eff}}=\tau$ and $t_{\mathrm{stop}}=\infty$ when $a_{\mathrm{lon}}=0$, and $T_{\mathrm{eff}}=\infty$ when $c^{2}+2a_{\mathrm{lon}}z\le0$ (the ego stops first). $T_{\mathrm{eff}}$ is recomputed with the hazard's own deceleration for a braking lead vehicle. For each side of the hazard, the required lateral displacement $L$ clears the hazard by $\mu_{\mathrm{lat}}$ beyond its predicted near edge for crossing routes:
\begin{equation}
    L=\min\!\big(0,\;\hat y_{\mathrm{lo}}-\mu_{\mathrm{lat}}-w\big),
\end{equation}
and by $d_{\min,\mathrm{lat}}$ (Lemma 4) beyond its current edge for the same direction and oncoming traffic, $L=\min(0,\,y_{\mathrm{lo}}-d_{\min,\mathrm{lat}}-w)$, where $w$ is the ego half-width (shown for passing on the hazard's left; the right side is symmetric). Passing behind a moving crossing hazard is decided by timing (RSS Def. 17, condition 3) rather than by displacement.

The lateral offset follows the profile $y(t)=L\,(1-\cos(\pi t/T))/2$, which reaches $L$ at $t=T$ with peak lateral acceleration
\begin{equation}
    a_{\mathrm{lat}}=\frac{\pi^{2}|L|}{2T^{2}}.
\end{equation}
A candidate is legal only if all of the following hold, where the bound on $a_{\mathrm{lat}}$ is the validity limit from \cite{polack_kinematic_2017} ($4.905$\,m\,s$^{-2}$ for $\mu_{\mathrm{tyre}}=1$ and $g=9.81$\,m\,s$^{-2}$), and $d_{\mathrm{kerb,left}}$ and $d_{\mathrm{kerb,right}}$ are the kerbs' lateral positions relative to the ego's route (left negative):
\begin{equation}
    a_{\mathrm{lat}}\le a^{\mathrm{lat}}_{\max,\mathrm{accel}}\le0.5\,\mu_{\mathrm{tyre}}g,
\end{equation}
\begin{equation}
    L-w\ge d_{\mathrm{kerb,left}}\;\wedge\;L+w\le d_{\mathrm{kerb,right}},
\end{equation}
\begin{equation}
    \sqrt{a_{\mathrm{lat}}^{2}+a_{\mathrm{lon}}^{2}}\le\mu_{\mathrm{tyre}}g.
\end{equation}
In addition, the manoeuvre is simulated with the kinematic bicycle model (\cref{sp:av-model-act}). It must reach at least $98\%$ of $L$ within $T$, essentially reaching it, overshoot $L$ by no more than $\mu_{\mathrm{lat}}$ in the $3$\,s after $T$, long enough for the offset to settle, and keep the ego's footprint inside the kerbs throughout. If it falls short, $a_{\mathrm{lat}}$ is raised by a factor of $1.25$ at a time, a step that reaches $a^{\mathrm{lat}}_{\max,\mathrm{accel}}$ in a few tries. The final position must be RSS-safe with respect to every other road user, by Lemma~2 or Lemma~3, and a swerve with braking must end at a speed of at least $v_{\mathrm{pass}}$, so that the ego passes the hazard rather than stopping beside it. The footprint $[L-w,\,L+w]$ assigns a lane tier (\cref{tab:lane-tiers}); a tier-4 manoeuvre into opposing traffic also requires the RSS Lemma 3 distance to any oncoming vehicle \cite{shalev-shwartz_formal_2018}.

Candidates are tried at eleven braking levels in steps of 10\% of $a_{\min,\mathrm{brake}}$, $a_{\mathrm{lon}}\in\{0,-0.1a_{\min,\mathrm{brake}},\dots,-a_{\min,\mathrm{brake}}\}$, from the least braking. The selected manoeuvre is the legal candidate with the least braking, with ties broken by the smallest $|a_{\mathrm{lat}}|$ and then the smallest $|L|$:
\begin{equation}
    (\mathrm{sign},L,a_{\mathrm{lat}},a_{\mathrm{lon}})=\arg\min_{\text{legal}}\big(|a_{\mathrm{lon}}|,\,|a_{\mathrm{lat}}|,\,|L|\big),
\end{equation}
where $\mathrm{sign}\in\{-1,0,+1\}$ is the swerve direction (left, none, right). If no candidate is legal at any level, $\mathrm{sign}=0$ and the ego brakes in a straight line.

\begin{table}[ht]
  \caption{Lane Manoeuvre Tiers}
  \label{tab:lane-tiers}
  \centering
  \begin{tabular}{@{}cl@{}}
    \toprule
    Tier & Description \\
    \midrule
    1 &  Inside the ego's lane entirely  \\
    2  & Straddles the lane line \\
    3 & Full lane change\\
    4 & Crosses the centre line into opposing traffic\\
    \bottomrule
  \end{tabular}
\end{table}

The plan layer passes $\{\mathrm{sign},L,a_{\mathrm{lat}},a_{\mathrm{lon}},t_{\mathrm{decision}}\}$ to the act layer, where $t_{\mathrm{decision}}$ is the time the decision takes effect, $t_{\mathrm{lat}}$ after the deciding window ends.

\subsection{Act}
\label{sp:av-model-act}

The ego's trajectory is generated using the kinematic bicycle model \cite{polack_kinematic_2017} (Eqs. 2a-2e), with state $[X,Y,\psi,v]$, where $(X,Y)$ is the rear axle's position in the road plane, and $\dot v=a_{\mathrm{lon}}$, integrated with fourth-order Runge-Kutta (RK4) at $h=0.01$\,s. The steer is clipped to the kinematic bicycle model's lateral-acceleration limit \cite{polack_kinematic_2017} (Eq. 13) and to a steering rate of $0.4$\,rad\,s$^{-1}$, the limit of the CommonRoad reference vehicles \cite{althoff_commonroad_2017}.

\subsubsection{Manoeuvre.} The manoeuvre is defined relative to the lane the ego is driving, so that it follows the road through curves. With $t_0=t_{\mathrm{decision}}$, the rear axle's reference offset from its starting line along the lane is
\begin{equation}
    y_{\mathrm{ref}}(t)=-\mathrm{sign}\cdot|L|\,\frac{1-\cos\!\big(\pi\,(t-t_0)/T_{\mathrm{man}}\big)}{2}
\end{equation}
for $t_0\le t\le t_0+T_{\mathrm{man}}$, held at $y_{\mathrm{ref}}(t_0+T_{\mathrm{man}})$ afterwards, where the minus sign converts $\mathrm{sign}$ to the bicycle model's frame and $T_{\mathrm{man}}=\pi\sqrt{|L|/(2a_{\mathrm{lat}})}\le T$ is the lane change's duration at the selected $a_{\mathrm{lat}}$. Steering is pure pursuit of this reference, with the target point $\max(0.3\,\mathrm{s}\times v,\;4\,\mathrm{m})$ ahead along the lane, a short preview that scales with speed, with a minimum so that steering stays stable at low speed:
\begin{equation}
    \delta=\arctan\!\frac{2\,\ell\,\sin\alpha}{\sqrt{(X_{\mathrm{tgt}}-X)^2+(Y_{\mathrm{tgt}}-Y)^2}},
\end{equation}
where $\ell$ is the wheelbase, $(X_{\mathrm{tgt}},Y_{\mathrm{tgt}})$ the target point and $\alpha$ its bearing from the rear axle relative to the ego's heading. Braking at $a_{\mathrm{lon}}$ is applied during the lane change and released when it ends. Once the hazard is behind the ego by both half-lengths plus a $0.5$\,m margin, equal to $\mu_{\mathrm{lat}}$, the same profile, started no earlier than $t_0+T_{\mathrm{man}}$, returns the ego to its starting line. If no manoeuvre is legal ($\mathrm{sign}=0$), the ego instead brakes in a straight line at $a_{\mathrm{brake}}$.

\subsubsection{Trajectory length.} A swerve is simulated until the ego has passed the hazard, extending the trajectory up to $20$\,s after the decision if needed. Once the hazard has been passed, the trajectory ends where the known road ends, since beyond it the lane geometry is not available. A run that collides is scored at its first collision.

\subsubsection{Scoring.} The ego's footprint is checked at every timestep against the hazard, every other recorded road user, and the road edges so that leaving the road also counts as contact. Vehicles and cyclists are oriented boxes and the pedestrian is a disc of radius $0.3$\,m, about a pedestrian's half-width, whose distance to the ego is the distance from its centre to the ego's box minus its radius. Each oriented box $B$ has centre $(X_B,Y_B)$, heading $\psi_B$, and half-extents $e_\ell$ (length) and $e_w$ (width). Its corners are
\begin{equation}
\begin{aligned}
    c_k=\big(&X_B+a_k\cos\psi_B-b_k\sin\psi_B,\\
             &Y_B+a_k\sin\psi_B+b_k\cos\psi_B\big),
\end{aligned}
\end{equation}
\begin{equation}
    (a_k,b_k)\in\{(\pm e_\ell,\pm e_w)\},
\end{equation}
ordered cyclically so that consecutive corners share an edge. Overlap with each obstacle is computed using the Separating Axis Theorem (SAT), on axes $\mathbf{u}\in\{(\cos\psi,\sin\psi),(-\sin\psi,\cos\psi)\}$ for $\psi\in\{\psi_{\mathrm{ego}},\psi_{\mathrm{obs}}\}$:
\begin{equation}
    \Pi_B(\mathbf{u})=\Big[\min_k c_k\!\cdot\!\mathbf{u},\;\max_k c_k\!\cdot\!\mathbf{u}\Big],
\end{equation}
\begin{equation}
\begin{aligned}
    \mathrm{ov}(\mathbf{u})=\;&\min\!\big(\max \Pi_{\mathrm{ego}},\max \Pi_{\mathrm{obs}}\big)\\
    &-\max\!\big(\min \Pi_{\mathrm{ego}},\min \Pi_{\mathrm{obs}}\big).
\end{aligned}
\end{equation}
If $\mathrm{ov}(\mathbf{u})<0$ for any $\mathbf{u}$, the boxes are apart and $d_{\mathrm{gap}}$ is the minimum corner-to-edge distance over all $32$ pairs. Otherwise they overlap and $d_{\mathrm{gap}}=-\max(0,\min_{\mathbf{u}}\mathrm{ov}(\mathbf{u}))$. The corner-to-edge distance is
\begin{equation}
    \lambda_{\mathrm{ce}}=\operatorname{clip}\!\left(\frac{(c_k-c_j)\cdot(c_{j+1}-c_j)}{\lVert c_{j+1}-c_j\rVert^{2}},0,1\right),
\end{equation}
\begin{equation}
    d_{\mathrm{ce}}=\big\lVert c_k-c_j-\lambda_{\mathrm{ce}}(c_{j+1}-c_j)\big\rVert.
\end{equation}
Indexing the simulated trajectory by timestep $i\in\{0,\dots,N_t\}$, with $t[i]=t_0+ih$, the minimum clearance is $d_{\mathrm{clear}}=\min_{0\le i\le N_t} d_{\mathrm{gap}}[i]$, and a collision occurs if $d_{\mathrm{clear}}\le0$. With $i_c$ the first index such that $d_{\mathrm{gap}}[i_c]\le0$,
\begin{equation}
    \zeta_c=\frac{d_{\mathrm{gap}}[i_c-1]}{d_{\mathrm{gap}}[i_c-1]-d_{\mathrm{gap}}[i_c]},
\end{equation}
\begin{equation}
    t_{\mathrm{impact}}=t[i_c-1]+\zeta_c\,\big(t[i_c]-t[i_c-1]\big),
\end{equation}
and the impact speed is interpolated in the same way. The outcome of each case is then scored as:
\begin{equation}
    \text{outcome}=
    \begin{cases}
    \text{collided}, & d_{\mathrm{clear}}\le0,\\
    \text{avoided}, & \mathrm{sign}\ne0,\;a_{\mathrm{lon}}=0,\\
    \text{avoided with braking}, & \mathrm{sign}\ne0,\;a_{\mathrm{lon}}<0,\\
    \text{emergency braking}, & \mathrm{sign}=0,
    \end{cases}
\end{equation}
where the last three apply only when $d_{\mathrm{clear}}>0$, and emergency braking means that no lateral manoeuvre was legal, so the ego stopped short of the hazard by braking in a straight line.

\section{Experiment Details}
\label{sp:exp-design}

\subsection{Planning Module Grid} \cref{tab:collision-by-scenario}, Exps.~2 and~3 are rerun on all 1,350 scenarios under ten planning modules, each changing one constant one step either side of its default (\cref{tab:plan-grid}), and under each only the encounters its oracle avoids are kept, so the oracle scores 0\% under every planning module.

\begin{table}[ht]
  \centering
    \caption{The planning module grid. Each planning module changes one constant of \cref{tab:plan-params} to one of these values. The planning module uses confidence only through $\mathrm{snr} > \mathrm{conf}_{\min}\,\mathrm{snr}_{\mathrm{ref}}$, so $\mathrm{snr}_{\mathrm{ref}}$ is applied through the equivalent $\mathrm{conf}_{\min}$, and is stepped by a third because halving it would repeat a $\mathrm{conf}_{\min}$ setting.}
  \label{tab:plan-grid}
  \small
  \begin{tabular}{@{}lll@{}}
    \toprule
    Symbol & Grid & Step \\
    \midrule
    $\rho$                        & 0.25, 0.45\,s          & one window ($T_w = 0.1$\,s) \\
    $k_{\mathrm{conf}}$           & 1, 3                   & one window \\
    $\mathrm{conf}_{\min}$        & 0.25, 0.75             & half the default \\
    $\mathrm{snr}_{\mathrm{ref}}$ & 20, 40                 & a third of the default \\
    $v_{\mathrm{settled}}$        & 0.25, 0.75\,m\,s$^{-1}$ & half the default \\
    \bottomrule
  \end{tabular}
\end{table}

\subsection{Damage Ranges}
All three damages change the ground-truth flow only inside the hazard mask, the only pixels the TTC estimator reads. \emph{Shrink} fits the hazard's flow as in \cref{sp:av-model-sense} and subtracts the a fraction $s$ of the fitted isotropic expansion, $\tfrac{1}{2}\mathrm{div}\,(x-\bar x,\ y-\bar y)$, about the mask centroid $(\bar x, \bar y)$, so the fitted divergence becomes $(1-s)\,\mathrm{div}$ while the translation at the centroid and any other flow are unchanged. \emph{Noise} adds independent Gaussian noise to each component of each pixel in each window. Its seed is fixed by the scenario, window, and $\sigma$, so the noise differs between windows but is identical between the reruns and the planning modules, which makes the comparison between the planning modules paired. \emph{Delay} replaces each window's flow field with the one from $n$ windows earlier, read at the hazard's pixels in that earlier window. A window whose earlier mask is below the 400-pixel hazard requirement is skipped. Each type is applied at 10 equally spaced levels of damage, and every scenario is run once at each level.

\section{Additional Results}

\begin{table}[ht]
  \centering
     \caption{Collisions (out of 1,350 scenarios) when TTC or lateral velocity (From GT) is taken from the ground truth (GT) and the other input keeps the network's estimate. Before: both inputs estimated. Removed: collisions the correction fixes. New: collisions it creates. After: Before $-$ Removed $+$ New. Networks as in \cref{tab:collision-by-scenario}.} 
   \label{tab:exp2-flips}
  \small
  \begin{tabular}{llrrrr}
    \toprule
    Network & From GT & Before & Removed & New & After \\
    \midrule
    OF & TTC     & 243 & 174 & 27 &  96 \\
       & Lateral & 243 &  87 & 32 & 188 \\
    SD & TTC     & 231 & 135 & 75 & 171 \\
       & Lateral & 231 &  88 & 26 & 169 \\
    ST & TTC     &  50 &  27 &  8 &  31 \\
       & Lateral &  50 &  21 &  9 &  38 \\
    \bottomrule
  \end{tabular}
\end{table}

\begin{table*}[!t]
\centering
\caption{AUROC of each error for separating collided from avoided runs (0.5: no separation; above 0.5: larger error in collided runs), at the oracle's decision window within the hazard mask, compared only within each case ID, with 95\% intervals over sites resampled within each case (10{,}000 resamples). 1PE and 3PE: share of pixels with end-point error above 1 and 3\,px; AE: angular error. Lower block: each planning module input's AUROC minus EPE's on the same runs, with the interval of the difference.}
\label{tab:auroc}
\footnotesize
\small
\setlength{\tabcolsep}{3pt}
\renewcommand{\arraystretch}{1.08}
\begin{tabular}{@{}l@{\hspace{24pt}}r@{\hspace{8pt}}>{\footnotesize\color{black!60}}r@{\color{black!60}\footnotesize\,--\,}>{\footnotesize\color{black!60}}l@{\hspace{24pt}}r@{\hspace{8pt}}>{\footnotesize\color{black!60}}r@{\color{black!60}\footnotesize\,--\,}>{\footnotesize\color{black!60}}l@{\hspace{24pt}}r@{\hspace{8pt}}>{\footnotesize\color{black!60}}r@{\color{black!60}\footnotesize\,--\,}>{\footnotesize\color{black!60}}l@{}}
\toprule
& \multicolumn{3}{c}{OF} & \multicolumn{3}{c}{SD} & \multicolumn{3}{c}{ST} \\
\cmidrule(lr){2-4}\cmidrule(lr){5-7}\cmidrule(lr){8-10}
Error & \multicolumn{1}{c}{AUROC} & \multicolumn{2}{c}{95\% CI} & \multicolumn{1}{c}{AUROC} & \multicolumn{2}{c}{95\% CI} & \multicolumn{1}{c}{AUROC} & \multicolumn{2}{c}{95\% CI} \\
\midrule
EPE                & 0.41 & 0.35 & 0.47 & 0.46 & 0.40 & 0.52 & 0.38 & 0.28 & 0.48 \\
1PE                & 0.44 & 0.38 & 0.51 & 0.50 & 0.45 & 0.56 & 0.53 & 0.38 & 0.67 \\
3PE                & 0.40 & 0.34 & 0.45 & 0.44 & 0.39 & 0.50 & 0.27 & 0.19 & 0.39 \\
AE                 & 0.41 & 0.35 & 0.48 & 0.44 & 0.38 & 0.51 & 0.68 & 0.56 & 0.78 \\
$e_{\mathrm{div}}$ & 0.57 & 0.52 & 0.62 & 0.58 & 0.52 & 0.64 & 0.46 & 0.37 & 0.55 \\
$e_\tau$           & 0.58 & 0.53 & 0.64 & 0.54 & 0.49 & 0.60 & 0.56 & 0.45 & 0.65 \\
$e_{v_2}$          & 0.54 & 0.48 & 0.60 & 0.53 & 0.47 & 0.58 & 0.68 & 0.58 & 0.76 \\
\midrule
$e_\tau - \mathrm{EPE}$     & $+$0.18 & 0.08 & 0.27 & $+$0.09 & 0.01 & 0.16 & $+$0.18 & 0.06 & 0.29 \\
$e_{v_2} - \mathrm{EPE}$    & $+$0.13 & 0.03 & 0.23 & $+$0.07 & $-$0.01 & 0.14 & $+$0.30 & 0.16 & 0.43 \\
\bottomrule
\end{tabular}
\end{table*}

\begin{table*}[t]
\centering
\caption{\cref{tab:collision-by-scenario} under each planning module of the grid, OF, over the 1,350 scenarios less those dropped (\cref{tab:plan-grid}).}
\label{tab:grid-table2}
\small
\begin{tabular}{@{}lrrrrrrrrrrr@{}}
\toprule
Planning module & \multicolumn{11}{c}{OF collision rate (\%)} \\
\cmidrule(lr){2-12}
& S1 & S2 & S3 & S4 & S5 & S6 & S7 & S8 & S9 & S10 & All \\
\midrule
Default & 1.5 & 4.4 & 18.5 & 36.3 & 8.9 & 29.6 & 0.7 & 29.6 & 43.7 & 6.7 & 18.0 \\
$\rho=0.25$\,s & 1.5 & 5.8 & 20.0 & 56.3 & 26.7 & 55.6 & 0.0 & 42.4 & 35.6 & 14.8 & 26.0 \\
$\rho=0.45$\,s & 2.2 & 0.7 & 20.0 & 24.4 & 4.4 & 16.3 & 1.5 & 29.6 & 38.3 & 4.6 & 13.8 \\
$k_{\mathrm{conf}}=1$ & 2.2 & 0.9 & 8.1 & 34.8 & 10.4 & 19.3 & 0.7 & 26.7 & 44.4 & 0.0 & 15.5 \\
$k_{\mathrm{conf}}=3$ & 2.2 & 4.6 & 21.5 & 43.7 & 4.4 & 47.4 & 0.7 & 31.2 & 45.2 & 9.0 & 21.3 \\
$\mathrm{conf}_{\min}=0.25$ & 2.2 & 4.4 & 18.5 & 37.0 & 8.9 & 31.1 & 0.7 & 28.9 & 43.7 & 6.7 & 18.2 \\
$\mathrm{conf}_{\min}=0.75$ & 3.0 & 4.4 & 19.3 & 36.3 & 8.9 & 34.8 & 0.7 & 31.1 & 44.4 & 6.7 & 19.0 \\
$\mathrm{snr}_{\mathrm{ref}}=20$ & 2.2 & 4.4 & 18.5 & 37.0 & 8.9 & 29.6 & 0.7 & 28.9 & 43.7 & 6.7 & 18.1 \\
$\mathrm{snr}_{\mathrm{ref}}=40$ & 2.2 & 4.4 & 19.3 & 37.0 & 8.9 & 34.1 & 0.7 & 31.1 & 44.4 & 6.7 & 18.9 \\
$v_{\mathrm{settled}}=0.25$ & 3.0 & 4.4 & 20.7 & 42.2 & 6.7 & 31.1 & 0.7 & 29.6 & 29.6 & 7.4 & 17.6 \\
$v_{\mathrm{settled}}=0.75$ & 1.5 & 4.4 & 17.0 & 32.1 & 9.6 & 30.4 & 0.7 & 29.6 & 49.6 & 6.7 & 18.1 \\
\bottomrule
\end{tabular}
\end{table*}

\begin{table*}[t]
\centering
\caption{As \cref{tab:grid-table2}, SD.}
\label{tab:grid-table2-sd}
\small
\begin{tabular}{@{}lrrrrrrrrrrr@{}}
\toprule
Planning module & \multicolumn{11}{c}{SD collision rate (\%)} \\
\cmidrule(lr){2-12}
& S1 & S2 & S3 & S4 & S5 & S6 & S7 & S8 & S9 & S10 & All \\
\midrule
Default & 2.2 & 2.2 & 7.4 & 33.3 & 2.2 & 30.4 & 0.7 & 24.4 & 53.3 & 14.8 & 17.1 \\
$\rho=0.25$\,s & 2.2 & 5.8 & 10.4 & 52.6 & 25.2 & 46.7 & 0.7 & 42.4 & 60.7 & 23.7 & 27.2 \\
$\rho=0.45$\,s & 1.5 & 0.0 & 11.1 & 23.0 & 1.5 & 17.0 & 0.7 & 22.4 & 45.2 & 13.0 & 13.0 \\
$k_{\mathrm{conf}}=1$ & 1.5 & 0.9 & 5.9 & 36.3 & 3.7 & 14.1 & 1.5 & 22.2 & 48.1 & 3.3 & 14.4 \\
$k_{\mathrm{conf}}=3$ & 4.4 & 1.5 & 12.6 & 48.9 & 2.2 & 44.4 & 0.7 & 29.6 & 58.5 & 14.0 & 21.9 \\
$\mathrm{conf}_{\min}=0.25$ & 2.2 & 2.2 & 7.4 & 34.1 & 2.2 & 24.4 & 0.7 & 23.0 & 54.1 & 14.8 & 16.5 \\
$\mathrm{conf}_{\min}=0.75$ & 2.2 & 2.2 & 9.6 & 37.0 & 2.2 & 41.5 & 0.7 & 28.1 & 54.8 & 15.6 & 19.4 \\
$\mathrm{snr}_{\mathrm{ref}}=20$ & 2.2 & 2.2 & 7.4 & 34.1 & 2.2 & 25.2 & 0.7 & 23.7 & 54.1 & 14.8 & 16.7 \\
$\mathrm{snr}_{\mathrm{ref}}=40$ & 2.2 & 2.2 & 7.4 & 35.6 & 2.2 & 36.3 & 0.7 & 27.4 & 54.8 & 15.6 & 18.4 \\
$v_{\mathrm{settled}}=0.25$ & 3.0 & 2.2 & 11.1 & 34.8 & 2.2 & 29.6 & 0.7 & 24.4 & 35.6 & 14.8 & 15.8 \\
$v_{\mathrm{settled}}=0.75$ & 2.2 & 2.2 & 6.7 & 32.8 & 2.2 & 31.9 & 0.7 & 24.4 & 55.6 & 14.8 & 17.3 \\
\bottomrule
\end{tabular}
\end{table*}

\begin{table*}[t]
\centering
\caption{As \cref{tab:grid-table2}, ST.}
\label{tab:grid-table2-st}
\small
\begin{tabular}{@{}lrrrrrrrrrrr@{}}
\toprule
Planning module & \multicolumn{11}{c}{ST collision rate (\%)} \\
\cmidrule(lr){2-12}
& S1 & S2 & S3 & S4 & S5 & S6 & S7 & S8 & S9 & S10 & All \\
\midrule
Default & 0.0 & 0.0 & 0.0 & 10.4 & 0.0 & 4.4 & 0.7 & 1.5 & 20.0 & 0.0 & 3.7 \\
$\rho=0.25$\,s & 0.0 & 4.2 & 0.0 & 10.4 & 9.6 & 6.7 & 0.7 & 4.0 & 19.3 & 20.0 & 7.5 \\
$\rho=0.45$\,s & 0.0 & 0.0 & 0.0 & 13.3 & 0.0 & 4.4 & 2.2 & 4.0 & 20.0 & 0.0 & 4.2 \\
$k_{\mathrm{conf}}=1$ & 0.0 & 0.0 & 0.0 & 13.3 & 0.0 & 3.7 & 0.7 & 0.7 & 22.2 & 0.0 & 4.3 \\
$k_{\mathrm{conf}}=3$ & 0.0 & 0.0 & 0.0 & 3.7 & 0.0 & 14.8 & 0.7 & 1.6 & 20.7 & 0.0 & 4.3 \\
$\mathrm{conf}_{\min}=0.25$ & 0.0 & 0.0 & 0.0 & 11.1 & 0.0 & 3.0 & 0.7 & 1.5 & 20.7 & 0.0 & 3.7 \\
$\mathrm{conf}_{\min}=0.75$ & 0.0 & 0.0 & 0.0 & 8.9 & 0.0 & 6.7 & 1.5 & 2.2 & 19.3 & 0.0 & 3.9 \\
$\mathrm{snr}_{\mathrm{ref}}=20$ & 0.0 & 0.0 & 0.0 & 11.1 & 0.0 & 3.0 & 0.7 & 1.5 & 20.7 & 0.0 & 3.7 \\
$\mathrm{snr}_{\mathrm{ref}}=40$ & 0.0 & 0.0 & 0.0 & 9.6 & 0.0 & 5.9 & 1.5 & 2.2 & 19.3 & 0.0 & 3.9 \\
$v_{\mathrm{settled}}=0.25$ & 0.0 & 0.0 & 0.0 & 11.1 & 0.0 & 3.7 & 0.7 & 1.5 & 18.5 & 0.7 & 3.6 \\
$v_{\mathrm{settled}}=0.75$ & 0.0 & 0.0 & 0.7 & 11.4 & 0.0 & 4.4 & 0.7 & 1.5 & 25.9 & 0.0 & 4.5 \\
\bottomrule
\end{tabular}
\end{table*}

\begin{table*}[t]
\centering
\caption{\cref{fig:exp2-swap} under each planning module of the grid: collision rate (\%) as estimated (Est.), with TTC from the ground truth (TTC) and with lateral velocity from the ground truth (Lat.), over the 1,350 scenarios less those dropped (\cref{tab:plan-grid}).}
\label{tab:grid-exp2}
\small
\begin{tabular}{@{}lrrrrrrrrr@{}}
\toprule
& \multicolumn{3}{c}{OF} & \multicolumn{3}{c}{SD} & \multicolumn{3}{c}{ST} \\
\cmidrule(lr){2-4}\cmidrule(lr){5-7}\cmidrule(lr){8-10}
Planning module & Est. & TTC & Lat. & Est. & TTC & Lat. & Est. & TTC & Lat. \\
\midrule
Default & 18.0 & 7.1 & 13.9 & 17.1 & 12.7 & 12.5 & 3.7 & 2.3 & 2.8 \\
$\rho=0.25$\,s & 26.0 & 9.0 & 22.5 & 27.2 & 16.9 & 20.8 & 7.5 & 2.8 & 6.9 \\
$\rho=0.45$\,s & 13.8 & 4.2 & 11.2 & 13.0 & 7.8 & 10.8 & 4.2 & 2.1 & 2.7 \\
$k_{\mathrm{conf}}=1$ & 15.5 & 9.4 & 11.6 & 14.4 & 16.1 & 10.2 & 4.4 & 3.9 & 3.4 \\
$k_{\mathrm{conf}}=3$ & 21.3 & 7.3 & 16.0 & 21.9 & 12.4 & 15.2 & 4.4 & 2.2 & 3.3 \\
$\mathrm{conf}_{\min}=0.25$ & 18.2 & 7.2 & 14.0 & 16.5 & 12.7 & 12.3 & 3.7 & 2.4 & 2.7 \\
$\mathrm{conf}_{\min}=0.75$ & 19.0 & 7.2 & 14.6 & 19.4 & 12.7 & 14.2 & 3.9 & 2.4 & 3.1 \\
$\mathrm{snr}_{\mathrm{ref}}=20$ & 18.1 & 7.2 & 13.8 & 16.7 & 12.7 & 12.2 & 3.7 & 2.4 & 2.8 \\
$\mathrm{snr}_{\mathrm{ref}}=40$ & 18.9 & 7.2 & 14.2 & 18.4 & 12.7 & 13.4 & 3.9 & 2.4 & 3.0 \\
$v_{\mathrm{settled}}=0.25$ & 17.6 & 4.9 & 13.4 & 15.8 & 10.4 & 11.9 & 3.6 & 1.7 & 2.7 \\
$v_{\mathrm{settled}}=0.75$ & 18.1 & 7.8 & 13.9 & 17.3 & 12.9 & 13.5 & 4.5 & 3.1 & 2.7 \\
\bottomrule
\end{tabular}
\end{table*}

\begin{table*}[t]
\centering
\caption{As \cref{tab:grid-exp2}, split into S4 and S9 and the other cases, for the SNNs (ST collides in under 1\% of the other cases).}
\label{tab:grid-exp2-cases}
\small
\begin{tabular}{@{}lrrrrrrrrrrrr@{}}
\toprule
& \multicolumn{6}{c}{OF} & \multicolumn{6}{c}{SD} \\
\cmidrule(lr){2-7}\cmidrule(lr){8-13}
& \multicolumn{3}{c}{Other cases} & \multicolumn{3}{c}{S4, S9} & \multicolumn{3}{c}{Other cases} & \multicolumn{3}{c}{S4, S9} \\
\cmidrule(lr){2-4}\cmidrule(lr){5-7}\cmidrule(lr){8-10}\cmidrule(lr){11-13}
Planning module & Est. & TTC & Lat. & Est. & TTC & Lat. & Est. & TTC & Lat. & Est. & TTC & Lat. \\
\midrule
Default & 12.5 & 0.2 & 13.1 & 40.0 & 34.8 & 17.4 & 10.6 & 0.3 & 11.6 & 43.3 & 62.2 & 16.3 \\
$\rho=0.25$\,s & 20.9 & 0.6 & 22.2 & 45.9 & 41.9 & 23.7 & 19.6 & 1.1 & 21.8 & 56.7 & 78.5 & 16.7 \\
$\rho=0.45$\,s & 9.8 & 0.1 & 9.8 & 30.8 & 21.6 & 17.2 & 8.3 & 0.0 & 8.9 & 33.2 & 40.8 & 18.8 \\
$k_{\mathrm{conf}}=1$ & 9.1 & 2.5 & 8.9 & 39.6 & 35.2 & 21.9 & 6.9 & 3.6 & 8.0 & 42.2 & 63.0 & 18.1 \\
$k_{\mathrm{conf}}=3$ & 15.2 & 0.2 & 14.6 & 44.4 & 34.4 & 21.5 & 13.6 & 0.3 & 14.0 & 53.7 & 58.5 & 20.0 \\
$\mathrm{conf}_{\min}=0.25$ & 12.7 & 0.2 & 13.2 & 40.4 & 35.2 & 17.4 & 9.6 & 0.3 & 11.2 & 44.1 & 62.2 & 16.7 \\
$\mathrm{conf}_{\min}=0.75$ & 13.6 & 0.2 & 13.8 & 40.4 & 35.2 & 17.8 & 12.8 & 0.3 & 13.2 & 45.9 & 62.2 & 18.1 \\
$\mathrm{snr}_{\mathrm{ref}}=20$ & 12.5 & 0.2 & 13.0 & 40.4 & 35.2 & 17.4 & 9.8 & 0.3 & 11.1 & 44.1 & 62.2 & 16.7 \\
$\mathrm{snr}_{\mathrm{ref}}=40$ & 13.4 & 0.2 & 13.5 & 40.7 & 35.2 & 17.0 & 11.8 & 0.3 & 12.4 & 45.2 & 62.2 & 17.4 \\
$v_{\mathrm{settled}}=0.25$ & 13.0 & 0.2 & 13.4 & 35.9 & 23.7 & 13.3 & 11.0 & 0.2 & 11.8 & 35.2 & 51.5 & 12.2 \\
$v_{\mathrm{settled}}=0.75$ & 12.5 & 0.2 & 13.1 & 41.0 & 38.7 & 17.3 & 10.7 & 0.3 & 11.7 & 44.4 & 64.3 & 21.1 \\
\bottomrule
\end{tabular}
\end{table*}

\begin{table*}[t]
\centering
\caption{\cref{fig:exp3-collision} under each planning module of the grid, shrunk expansion: the oracle's collision rate (\%) at each level, over the 1,350 scenarios less those dropped (\cref{tab:plan-grid}). Bottom row: the median TTC error at each level, the same under every planning module since the damage does not depend on it.}
\label{tab:grid-exp3-shrink}
\small
\begin{tabular}{@{}lrrrrrrrrrr@{}}
\toprule
Planning module & \multicolumn{10}{c}{Shrink $s$ (fraction of divergence removed)} \\
\cmidrule(lr){2-11}
& 0.05 & 0.10 & 0.15 & 0.20 & 0.25 & 0.30 & 0.35 & 0.40 & 0.45 & 0.50 \\
\midrule
Default & 0.4 & 1.1 & 2.6 & 3.3 & 3.0 & 6.0 & 9.3 & 15.0 & 29.3 & 45.8 \\
$\rho=0.25$\,s & 1.1 & 1.5 & 3.4 & 6.2 & 9.5 & 22.2 & 25.2 & 31.1 & 51.9 & 70.2 \\
$\rho=0.45$\,s & 2.3 & 1.5 & 2.9 & 3.0 & 4.9 & 6.8 & 7.7 & 10.6 & 12.6 & 23.3 \\
$k_{\mathrm{conf}}=1$ & 0.8 & 3.0 & 5.5 & 5.7 & 3.8 & 8.6 & 13.7 & 20.0 & 31.1 & 47.5 \\
$k_{\mathrm{conf}}=3$ & 0.8 & 1.2 & 2.3 & 3.1 & 3.1 & 6.2 & 9.5 & 15.8 & 29.5 & 42.6 \\
$\mathrm{conf}_{\min}=0.25$ & 0.4 & 1.1 & 2.6 & 3.3 & 3.0 & 5.9 & 9.4 & 15.0 & 29.3 & 45.9 \\
$\mathrm{conf}_{\min}=0.75$ & 0.4 & 1.1 & 2.6 & 3.3 & 3.0 & 5.9 & 9.4 & 14.2 & 27.5 & 45.4 \\
$\mathrm{snr}_{\mathrm{ref}}=20$ & 0.4 & 1.1 & 2.6 & 3.3 & 3.0 & 5.9 & 9.4 & 15.0 & 29.3 & 45.9 \\
$\mathrm{snr}_{\mathrm{ref}}=40$ & 0.4 & 1.1 & 2.6 & 3.3 & 3.0 & 5.9 & 9.4 & 15.0 & 27.5 & 45.9 \\
$v_{\mathrm{settled}}=0.25$ & 0.4 & 2.2 & 2.6 & 3.3 & 3.0 & 4.8 & 7.9 & 15.0 & 27.9 & 47.6 \\
$v_{\mathrm{settled}}=0.75$ & 1.0 & 1.8 & 2.2 & 2.9 & 3.6 & 6.7 & 8.2 & 15.8 & 32.6 & 46.1 \\
\midrule
Median $e_\tau$ (\%) & 5 & 11 & 18 & 25 & 33 & 43 & 54 & 67 & 82 & 100 \\
\bottomrule
\end{tabular}
\end{table*}

\begin{table*}[t]
\centering
\caption{As \cref{tab:grid-exp3-shrink}, noise added.}
\label{tab:grid-exp3-noise}
\small
\begin{tabular}{@{}lrrrrrrrrrr@{}}
\toprule
Planning module & \multicolumn{10}{c}{Noise $\sigma$ (px)} \\
\cmidrule(lr){2-11}
& 0.8 & 1.6 & 2.4 & 3.2 & 4.0 & 4.8 & 5.6 & 6.4 & 7.2 & 8.0 \\
\midrule
Default & 4.9 & 12.1 & 16.3 & 21.9 & 22.8 & 24.6 & 26.0 & 26.4 & 27.8 & 28.3 \\
$\rho=0.25$\,s & 3.7 & 10.0 & 14.6 & 21.2 & 22.4 & 23.8 & 24.6 & 24.8 & 27.2 & 28.7 \\
$\rho=0.45$\,s & 4.8 & 10.6 & 15.6 & 20.7 & 21.5 & 23.2 & 24.3 & 24.9 & 26.1 & 26.8 \\
$k_{\mathrm{conf}}=1$ & 2.6 & 7.2 & 11.6 & 15.3 & 19.9 & 22.4 & 22.2 & 24.5 & 25.5 & 25.8 \\
$k_{\mathrm{conf}}=3$ & 3.0 & 10.0 & 17.1 & 20.3 & 22.1 & 23.6 & 24.6 & 26.8 & 30.6 & 31.2 \\
$\mathrm{conf}_{\min}=0.25$ & 3.1 & 5.4 & 8.4 & 11.8 & 14.4 & 17.4 & 19.8 & 22.0 & 22.8 & 23.3 \\
$\mathrm{conf}_{\min}=0.75$ & 7.6 & 16.4 & 22.8 & 24.6 & 25.7 & 27.5 & 28.3 & 32.8 & 34.0 & 34.8 \\
$\mathrm{snr}_{\mathrm{ref}}=20$ & 4.4 & 6.4 & 11.9 & 14.2 & 18.6 & 21.9 & 23.0 & 23.7 & 24.4 & 25.2 \\
$\mathrm{snr}_{\mathrm{ref}}=40$ & 6.4 & 13.7 & 21.0 & 23.4 & 25.3 & 26.6 & 27.9 & 28.7 & 33.3 & 33.8 \\
$v_{\mathrm{settled}}=0.25$ & 4.9 & 12.2 & 16.2 & 21.9 & 22.8 & 24.6 & 26.0 & 26.4 & 27.8 & 28.3 \\
$v_{\mathrm{settled}}=0.75$ & 4.9 & 12.2 & 16.3 & 22.0 & 22.9 & 24.7 & 26.1 & 26.4 & 27.9 & 28.4 \\
\midrule
Median $e_\tau$ (\%) & 5 & 10 & 15 & 19 & 23 & 26 & 30 & 32 & 35 & 36 \\
\bottomrule
\end{tabular}
\end{table*}

\begin{table*}[t]
\centering
\caption{As \cref{tab:grid-exp3-shrink}, delayed.}
\label{tab:grid-exp3-delay}
\small
\begin{tabular}{@{}lrrrrrrrrrr@{}}
\toprule
Planning module & \multicolumn{10}{c}{Delay $n$ (windows)} \\
\cmidrule(lr){2-11}
& 2 & 4 & 6 & 8 & 10 & 12 & 14 & 16 & 18 & 20 \\
\midrule
Default & 0.1 & 0.8 & 2.2 & 4.1 & 6.5 & 8.9 & 9.3 & 11.3 & 13.1 & 16.2 \\
$\rho=0.25$\,s & 0.5 & 0.2 & 5.2 & 8.7 & 8.7 & 17.5 & 21.0 & 25.5 & 25.6 & 26.7 \\
$\rho=0.45$\,s & 0.4 & 1.1 & 2.2 & 3.4 & 6.8 & 7.6 & 9.9 & 11.2 & 11.3 & 13.1 \\
$k_{\mathrm{conf}}=1$ & 1.4 & 2.9 & 5.8 & 7.3 & 7.7 & 8.4 & 8.5 & 8.1 & 9.4 & 11.4 \\
$k_{\mathrm{conf}}=3$ & 0.5 & 1.2 & 1.5 & 2.7 & 2.7 & 5.4 & 6.5 & 8.7 & 10.2 & 13.1 \\
$\mathrm{conf}_{\min}=0.25$ & 0.1 & 0.8 & 2.2 & 4.1 & 6.5 & 8.9 & 9.3 & 11.3 & 13.1 & 16.2 \\
$\mathrm{conf}_{\min}=0.75$ & 0.1 & 0.8 & 2.2 & 4.1 & 6.5 & 8.9 & 9.3 & 11.3 & 13.1 & 16.2 \\
$\mathrm{snr}_{\mathrm{ref}}=20$ & 0.1 & 0.8 & 2.2 & 4.1 & 6.5 & 8.9 & 9.3 & 11.3 & 13.1 & 16.2 \\
$\mathrm{snr}_{\mathrm{ref}}=40$ & 0.1 & 0.8 & 2.2 & 4.1 & 6.5 & 8.9 & 9.3 & 11.3 & 13.1 & 16.2 \\
$v_{\mathrm{settled}}=0.25$ & 0.0 & 0.7 & 1.9 & 3.9 & 5.2 & 8.5 & 8.9 & 12.4 & 15.2 & 17.4 \\
$v_{\mathrm{settled}}=0.75$ & 0.1 & 0.8 & 1.9 & 3.9 & 6.2 & 8.6 & 9.0 & 11.0 & 12.8 & 15.6 \\
\midrule
Median $e_\tau$ (\%) & 5 & 10 & 14 & 18 & 22 & 27 & 31 & 35 & 39 & 43 \\
\bottomrule
\end{tabular}
\end{table*}

\clearpage

\end{document}